\documentclass[letterpaper]{article}
\usepackage[preprint]{aaai2027}
\usepackage[hyphens]{url}
\usepackage{graphicx}
\usepackage{natbib}
\usepackage{caption}
\usepackage{amsmath,amssymb,mathtools}
\usepackage{booktabs,tabularx,array}
\usepackage{tikz}
\usetikzlibrary{arrows.meta,positioning,calc,fit,backgrounds,patterns}
\newcolumntype{Y}{>{\raggedright\arraybackslash}X}
\newcolumntype{L}[1]{>{\raggedright\arraybackslash}p{#1}}
\title{A Spatially Structured Field-to-LLM Interface for Scientific Numerical Reasoning}
\author{
    Yixuan Wang\textsuperscript{1},
    Yujie Tang\textsuperscript{2}\corresponding,
    Guannan He\textsuperscript{2}
}

\affiliations{
    \textsuperscript{1}School of Mechanics and Engineering Science, Peking University, Beijing, China\\
    \textsuperscript{2}School of Advanced Manufacturing and Robotics, Peking University, Beijing, China\\
    2501213247@stu.pku.edu.cn,
    yujietang@pku.edu.cn,
    gnhe@pku.edu.cn
}
\begin{document}
\maketitle
\begin{abstract}
Numerical simulations represent physical quantities as spatial fields, whose analysis often requires retrieving values and comparing different locations or regions. Large language models (LLMs) offer a natural-language interface for such queries, but connecting their token-based computation to numerical fields requires preserving both scalar values and spatial relationships. We introduce a spatially structured interface that enables a frozen LLM to answer natural-language questions about single-variable, two-dimensional numerical fields. The interface partitions each field into rectangular blocks and represents each block with paired contextual and numerical features. A field encoder and spatial adapter capture spatial context, while a numerical encoder embeds the scalar values within each block. Through gated cross-attention, the LLM uses contextual features to locate relevant spatial evidence and combines contextual and numerical features to generate numerical values or coordinates. We train the interface with autoregressive answer generation and auxiliary numerical reconstruction, keeping the pretrained LLM fixed. We evaluate the interface through multiple-choice and generative question answering. It achieves 92.54\% validation macro accuracy on multiple-choice questions and 76.31\% test macro accuracy on generated numerical and coordinate answers.
\end{abstract}

\begin{links}
    \link{Code}{https://github.com/lszsnmlmzsby/field-to-LLM-interface/tree/AAAI2027}
\end{links}

\section{Introduction}

Scientific simulations, laboratory experiments, and sensor networks routinely produce numerical fields for variables such as velocity, pressure, density, and temperature. For example, in oil and gas exploration and development, engineers integrate seismic wavefields, well logs, and core measurements with geological interpretation reports and sedimentological knowledge to evaluate geological targets and assess their hydrocarbon potential. When the required operation is specified in advance, numerical solvers and visualization systems support structured analyses, while learned surrogates can approximate predefined simulation mappings~\citep{lu2021deeponet,li2021fno,pfaff2021mesh,lam2023graphcast}. On the other hand, exploratory analysis is less predictable: A scientist may compare multiple regions or conditions, inspect a local pattern, or compute a diagnostic under a newly defined criterion. Such requests often require a new query program, visualization configuration, or post-processing pipeline.

Large language models (LLMs) provide a natural-language interface for such diverse questions~\citep{brown2020gpt3,achiam2023gpt4,qwen2025qwen25}. Tool-augmented methods allow an LLM to invoke numerical or visualization operations~\citep{yao2023react,schick2023toolformer}. In a tool-based workflow, the information returned to the model depends on the operations it invokes. Giving the LLM a representation of the field would also let it examine spatial evidence while interpreting the question, before deciding which answer or further computation is needed. This motivates a direct interface through which language representations can access numerical values at the requested locations.

The main obstacle to this approach is representation. Studies of numerical prediction and magnitude encoding show that the representation of numbers affects language models' numerical precision~\citep{spithourakis2018numeracy,wallace2019numbers}; methods such as NumGPT and xVal develop explicit number representations~\citep{jin2021numgpt,golkar2023xval}. Serializing a dense field as text preserves readable values but yields long sequences and expresses spatial relations through formatting and token order. Rendering the field as an image makes spatial patterns visible, but color mapping can affect the perception of numerical values~\citep{crameri2020misuse}, and quantization or resizing can remove detail needed for precise readout. Work on chart reasoning similarly combines visual information with explicit structured values for numerical analysis~\citep{masry2022chartqa,liu2022matcha,liu2022deplot}. A field interface should therefore preserve access to scalar values as well as their spatial relationships.

Multimodal systems provide a useful architectural precedent: Non-text encoders can expose continuous representations to a language model through prefixes, cross-attention, learned queries, or projection layers~\citep{tsimpoukelli2021frozen,alayrac2022flamingo,li2023blip2,liu2023llava}. For numerical fields, the interface should retain numerical evidence together with its location in the grid. We therefore propose a \textbf{spatially structured Field-to-LLM interface}. For a field \(X\in\mathbb{R}^{m\times n}\), the interface produces one feature-sequence position per rectangular block. We call this correspondence \emph{grid-aligned}: Each sequence position remains associated with a known block of cells. A field encoder and spatial adapter produce contextual features for each block, while a numerical encoder embeds the ordered scalar values within the same block. Gated cross-attention lets the frozen LLM read these paired features at selected decoder layers. The natural-language question guides which spatial evidence to retrieve, and contextual and numerical features jointly contribute to the answer.

\begin{figure*}[t]
    \centering
    \begingroup
\input{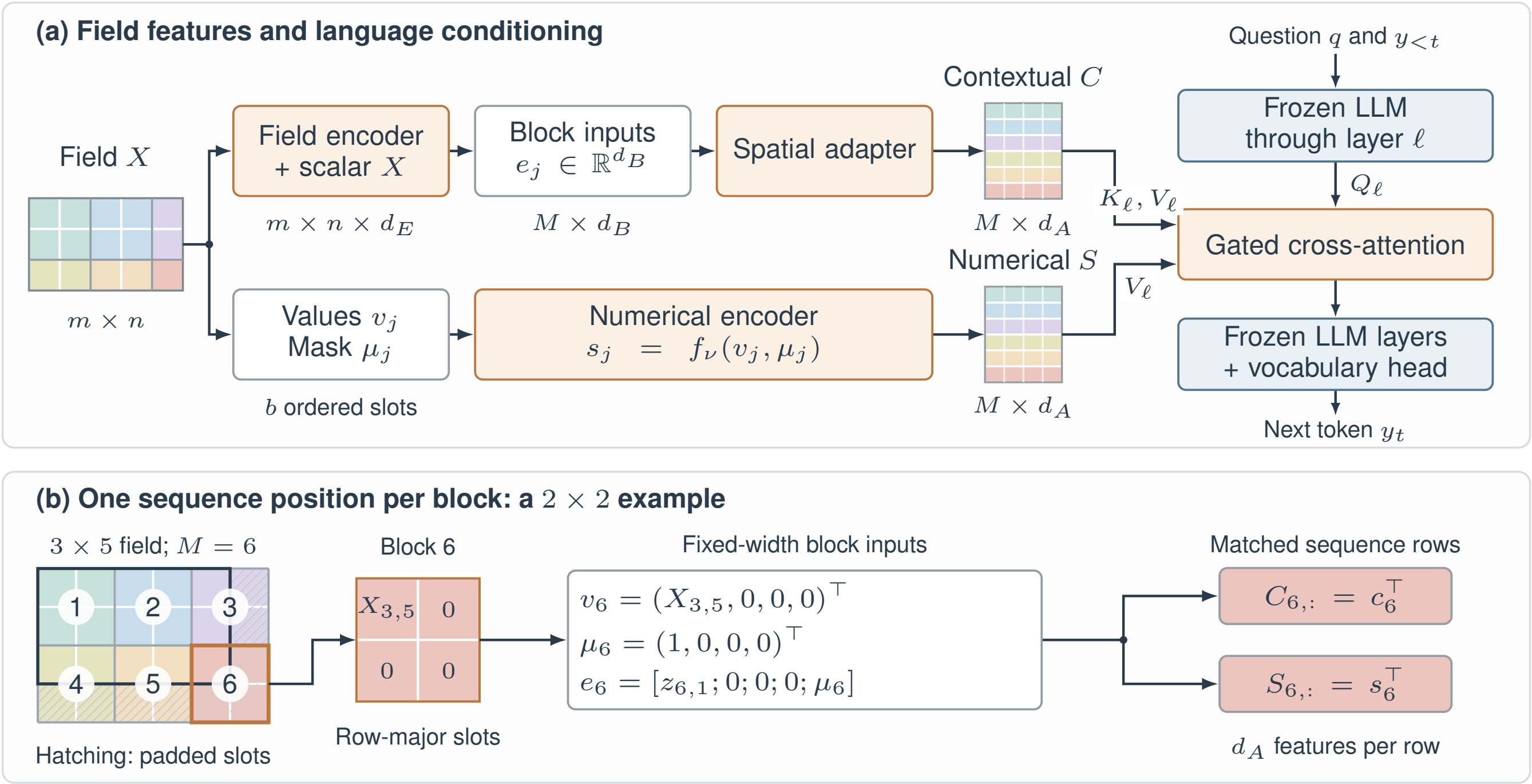}
\resizebox{\linewidth}{!}{%
\begin{tikzpicture}[x=1cm,y=1cm,font=\sffamily\fontsize{7}{8}\selectfont,text=ink,
  figlabel/.append style={font=\sffamily\fontsize{7}{8}\selectfont},
  figsmall/.append style={font=\sffamily\fontsize{6}{7}\selectfont},
  paneltitle/.append style={font=\sffamily\bfseries\fontsize{7}{8}\selectfont},
  stage/.style={minimum height=.82cm,inner sep=3pt},
  portlabel/.style={figsmall,fill=white,inner sep=1pt}]
\path[use as bounding box] (-.05,-.05) rectangle (13.95,7.15);
\draw[panel] (0,3.05) rectangle (13.9,7.10);
\node[paneltitle] at (.18,6.82) {(a) Field features and language conditioning};

\node[figlabel] at (.94,5.70) {Field $X$};
\begin{scope}[shift={(.24,4.48)},x=.28cm,y=.28cm]
\foreach \r in {0,...,2}{\foreach \c in {0,...,4}{
  \pgfmathtruncatemacro{\bid}{3*floor(\r/2)+floor(\c/2)+1}
  \ifcase\bid\or\def\clr{blockone}\or\def\clr{blocktwo}\or\def\clr{blockthree}\or\def\clr{blockfour}\or\def\clr{blockfive}\or\def\clr{blocksix}\fi
  \filldraw[fill=\clr,draw=white,line width=.55pt] (\c,{2-\r}) rectangle +(1,1);
}}
\draw[ink!60,line width=.55pt] (0,0) rectangle (5,3);
\draw[ink!50,line width=.55pt] (2,0)--(2,3) (4,0)--(4,3) (0,1)--(5,1);
\end{scope}
\node[figsmall] at (.94,4.20) {$m\times n$};
\coordinate (split) at (1.88,4.90);
\draw[ink,line width=.65pt] (1.64,4.90)--(split);
\fill[ink] (split) circle (1pt);

\node[trainbox,stage,text width=1.75cm] (enc) at (3.08,5.75) {Field encoder\\+ scalar $X$};
\node[paperbox,stage,text width=1.75cm] (pack) at (5.28,5.75) {Block inputs\\$e_j\in\mathbb{R}^{d_B}$};
\node[trainbox,stage,text width=1.75cm] (adapter) at (7.48,5.75) {Spatial adapter};
\node[paperbox,stage,text width=1.75cm] (values) at (3.08,4.08) {Values $v_j$\\Mask $\mu_j$};
\node[trainbox,stage,text width=3.95cm] (num) at (6.38,4.08) {Numerical encoder\\$s_j=f_\nu(v_j,\mu_j)$};
\draw[flow] (split) |- (enc.west);
\draw[flow] (split) |- (values.west);
\draw[flow] (enc.east)--(pack.west);
\draw[flow] (pack.east)--(adapter.west);
\draw[flow] (values.east)--(num.west);
\node[figsmall] at (3.08,5.08) {$m\times n\times d_E$};
\node[figsmall] at (5.28,5.08) {$M\times d_B$};
\node[figsmall] at (3.08,3.42) {$b$ ordered slots};

\fieldmatrix{8.94}{5.315}{.70}
\fieldmatrix{8.94}{3.645}{.70}
\node[figlabel] at (9.29,6.43) {Contextual $C$};
\node[figlabel] at (9.29,4.76) {Numerical $S$};
\node[figsmall] at (9.29,5.08) {$M\times d_A$};
\node[figsmall] at (9.29,3.42) {$M\times d_A$};
\draw[flow] (adapter.east)--(8.94,5.75);
\draw[flow] (num.east)--(8.94,4.08);

\node[figsmall,inner sep=1pt] (text) at (12.13,6.78) {Question $q$ and $y_{<t}$};
\node[frozenbox,stage,minimum height=.64cm,inner ysep=2pt,text width=2.65cm] (before) at (12.13,5.98) {Frozen LLM\\through layer $\ell$};
\node[trainbox,stage,minimum height=.64cm,inner ysep=2pt,text width=2.65cm] (cross) at (12.13,4.90) {Gated cross-attention};
\node[frozenbox,stage,minimum height=.64cm,inner ysep=2pt,text width=2.65cm] (after) at (12.13,3.90) {Frozen LLM layers\\+ vocabulary head};
\node[figsmall,inner sep=1pt] (next) at (12.13,3.20) {Next token $y_t$};
\draw[flow,-{Latex[length=1.2mm,width=.9mm]}] (text.south)--(before.north);
\draw[flow,-{Latex[length=1.2mm,width=.9mm]}] (before.south)--node[figsmall,right] {$Q_\ell$} (cross.north);
\draw[flow,-{Latex[length=1.2mm,width=.9mm]}] (cross.south)--(after.north);
\draw[flow,-{Latex[length=1.2mm,width=.9mm]}] (after.south)--(next.north);
\draw[flow] (9.64,5.75)--(10.12,5.75)--(10.12,5.08)--([yshift=1.8mm]cross.west);
\draw[flow] (9.64,4.08)--(10.12,4.08)--(10.12,4.72)--([yshift=-1.8mm]cross.west);
\node[portlabel] at (10.34,5.30) {$K_\ell,V_\ell$};
\node[portlabel] at (10.34,4.50) {$V_\ell$};

\draw[panel] (0,0) rectangle (13.9,2.83);
\node[paneltitle] at (.18,2.57) {(b) One sequence position per block: a $2\times2$ example};
\node[figsmall] at (1.37,2.15) {$3\times5$ field; $M=6$};
\node[figsmall] at (3.78,2.15) {Block 6};
\node[figsmall] at (7.30,2.15) {Fixed-width block inputs};
\node[figsmall] at (12.13,2.15) {Matched sequence rows};
\begin{scope}[shift={(.32,.55)},x=.35cm,y=.35cm]
\foreach \r in {0,...,3}{\foreach \c in {0,...,5}{
  \pgfmathtruncatemacro{\bid}{3*floor(\r/2)+floor(\c/2)+1}
  \ifcase\bid\or\def\clr{blockone}\or\def\clr{blocktwo}\or\def\clr{blockthree}\or\def\clr{blockfour}\or\def\clr{blockfive}\or\def\clr{blocksix}\fi
  \filldraw[fill=\clr,draw=white,line width=.55pt] (\c,{3-\r}) rectangle +(1,1);
  \ifnum\r=3 \fill[pattern=north east lines,pattern color=ink!25] (\c,{3-\r}) rectangle +(1,1);\else
    \ifnum\c=5 \fill[pattern=north east lines,pattern color=ink!25] (\c,{3-\r}) rectangle +(1,1);\fi
  \fi
}}
\draw[ink!45,line width=.6pt] (0,0) grid[step=2] (6,4);
\draw[ink,line width=.8pt] (0,1) rectangle (5,4);
\foreach \j/\xx/\yy in {1/1/3,2/3/3,3/5/3,4/1/1,5/3/1,6/5/1}{
  \node[font=\sffamily\fontsize{7}{8}\selectfont,fill=white,fill opacity=.9,text opacity=1,inner sep=1.1pt,circle] at (\xx,\yy) {\j};
}
\draw[trainstroke,line width=1pt] (4,0) rectangle (6,2);
\end{scope}
\node[figsmall] at (1.37,.23) {Hatching: padded slots};
\foreach \dx/\dy/\txt in {0/1/{$X_{3,5}$},1/1/{$0$},0/0/{$0$},1/0/{$0$}}{
  \filldraw[fill=blocksix,draw=white,line width=.6pt] ({3.22+.56*\dx},{.74+.56*\dy}) rectangle +(.56,.56);
  \node[figsmall] at ({3.50+.56*\dx},{1.02+.56*\dy}) {\txt};
}
\draw[trainstroke,line width=.6pt] (3.22,.74) rectangle (4.34,1.86);
\draw[flow] (2.42,.90)--(2.82,.90)--(2.82,1.30)--(3.22,1.30);
\node[figsmall] at (3.78,.40) {Row-major slots};
\node[paperbox,text width=4.1cm,minimum height=1.25cm,align=left] (ordered) at (7.30,1.30) {
  $v_6=(X_{3,5},0,0,0)^\top$\\[2pt]
  $\mu_6=(1,0,0,0)^\top$\\[2pt]
  $e_6=[z_{6,1};0;0;0;\mu_6]$
};
\draw[flow] (4.34,1.30)--(ordered.west);
\node[paperbox,fill=blocksix,text width=1.90cm,minimum height=.45cm] (c6) at (12.13,1.70) {$C_{6,:}=c_6^\top$};
\node[paperbox,fill=blocksix,text width=1.90cm,minimum height=.45cm] (s6) at (12.13,.90) {$S_{6,:}=s_6^\top$};
\coordinate (rowfork) at (10.20,1.30);
\draw[ink,line width=.65pt] (ordered.east)--(rowfork);
\fill[ink] (rowfork) circle (1pt);
\draw[flow] (rowfork) |- (c6.west);
\draw[flow] (rowfork) |- (s6.west);
\node[figsmall] at (12.13,.32) {$d_A$ features per row};
\end{tikzpicture}%
}
\endgroup
    \caption{Grid-aligned field-to-LLM interface. \textbf{(a)} The contextual and numerical sequences \(C,S\in\mathbb{R}^{M\times d_A}\) have \(M\) rows, one per block, and feature width \(d_A\). Language hidden states supply queries; \(C\) supplies keys, and \(C\) and \(S\) jointly supply values. One of the cross-attention modules inserted between frozen LLM layers is shown. \textbf{(b)} A \(3\times5\) field with \(2\times2\) blocks illustrates the ordering. Each block has four row-major slots; boundary slots are zero-padded and marked by a validity mask. The sixth block supplies the sixth row of both sequences. Section~\ref{sec:method} defines the representations and dimensions.}
    \label{fig:interface-overview}
\end{figure*}

The interface is trained through question--answer supervision while the LLM remains frozen. The field encoder, spatial adapter, numerical encoder, and cross-attention modules are trained end to end; an auxiliary reconstruction objective trains the numerical features to retain the input values. The same construction applies to rectangular fields of different heights and widths. We evaluate the interface through multiple-choice and generative question answering, including experiments with \(1\times1\) and \(2\times2\) blocks. Figure~\ref{fig:interface-overview} summarizes the inference computation.

Our contributions are as follows:
\begin{itemize}
    \item We introduce a grid-aligned interface that connects spatial context and numerical values to a frozen LLM through gated cross-attention.
    \item We organize field features into rectangular blocks with a configurable shape, preserving explicit spatial correspondence for variable rectangular grids.
    \item We evaluate field-conditioned answering through multiple-choice and generative questions, obtaining 92.54\% validation macro accuracy on multiple-choice questions and 76.31\% test macro accuracy on generative questions.
\end{itemize}


\section{Related Work}

\subsection{Numerical Representations and Time-Series Modeling}

Numerical representation is a longstanding topic in language modeling. \citet{spithourakis2018numeracy} evaluated and improved numerical prediction. \citet{wallace2019numbers} probed numerical magnitude in pretrained embeddings and found that numerical precision varies across token representations, while \citet{thawani2021survey} surveyed the broader design space for representing numbers in NLP. NumGPT separates numerical properties from ordinary word representations to improve generative numeracy~\citep{jin2021numgpt}. xVal represents numbers through continuous scaling within a scientific language model~\citep{golkar2023xval}. Beyond scalar magnitude, \citet{ethayarajh2019contextual} characterized the nonuniform distribution of contextualized language representations over directions. These studies inform the choice of representations for connecting numerical data to language models.

Time-series research provides related methods for organizing continuous numerical signals. PatchTST divides a sequence into patch tokens to shorten the input and capture local temporal patterns~\citep{nie2023patchtst}. GPT4TS adapts a pretrained language model to forecasting, classification, and anomaly detection~\citep{zhou2023gpt4ts}. Time-LLM maps time-series patches into a language-model-compatible space through learned text prototypes~\citep{jin2024timellm}. Chronos quantizes scaled observations into a vocabulary for probabilistic forecasting~\citep{ansari2024chronos}, whereas MOMENT learns general time-series representations through large-scale pretraining~\citep{goswami2024moment}. TEST aligns time-series embeddings with an LLM's input embedding space using instance-wise, feature-wise, and text-prototype contrastive objectives, then learns soft prompts for the frozen LLM~\citep{sun2024test}. Our interface associates each field-feature position with a known grid block and pairs its spatial context with a separate numerical feature, supporting questions about values and coordinates in two-dimensional fields.

\subsection{Multimodal Interfaces to Language Models}

Continuous prompting shows that an LLM can process learned vectors that do not correspond to vocabulary token IDs. Prefix-Tuning inserts trainable continuous vectors into attention layers~\citep{li2021prefix}, while Prompt Tuning learns continuous tokens in the input embedding sequence~\citep{lester2021prompt}. Perceiver IO uses cross-attention and a latent bottleneck to handle inputs with different structures~\citep{jaegle2022perceiver}. These methods provide general mechanisms for continuous interfaces.

Vision-language systems provide a closer precedent for connecting an encoded modality to an LLM. Frozen uses visual-encoder outputs as a continuous prefix~\citep{tsimpoukelli2021frozen}. Flamingo resamples visual features into learned latents and exposes them to language representations through gated cross-attention~\citep{alayrac2022flamingo}. BLIP-2 trains a Q-Former with learned queries between a vision encoder and an LLM~\citep{li2023blip2}, whereas LLaVA learns a projection into the LLM embedding space before visual instruction tuning~\citep{liu2023llava}. A complementary line of work learns shared spaces across modalities: CLIP uses image-text contrastive learning~\citep{radford2021clip}, ALIGN scales a related objective with noisy image-text pairs~\citep{jia2021align}, and ImageBind extends shared-space learning beyond image and text~\citep{girdhar2023imagebind}. CEPE encodes long text in chunks with a small encoder and lets a frozen decoder access the encoded context through cross-attention~\citep{yen2024cepe}. For numerical fields, our interface assigns each field-feature position to a known grid block and supplies paired contextual and numerical features at that position.

\section{Method}
\label{sec:method}

\subsection{Notation}

Individual feature vectors are column vectors. A sequence of \(T\) vectors \(h_t\in\mathbb{R}^{d}\) is represented by a matrix \(H\in\mathbb{R}^{T\times d}\), where \(H_{t,:}=h_t^{\top}\). We write \(\operatorname{LN}\) for standard LayerNorm, applied independently to each row of a sequence matrix. We use \([\cdot;\cdot]\) for concatenation within a column vector and \(\operatorname{Concat}\) for concatenation of attention-head outputs along the feature dimension. Bias addition to a sequence matrix denotes the usual broadcast over its rows.

\subsection{Problem Formulation and Interface Overview}

Let \(X\in\mathbb{R}^{m\times n}\) be a scalar numerical field on a regular two-dimensional grid. A \emph{cell} is one location \((r,c)\), with \(r\in\{1,\ldots,m\}\) and \(c\in\{1,\ldots,n\}\). Given \(X\) and a natural-language question \(q\), our interface supplies field features to a pretrained causal LLM through gated cross-attention modules inserted between its layers. The LLM processes \(q\) as text and generates an answer sequence \(y=(y_1,\ldots,y_L)\), while its pretrained parameters \(\theta\) remain fixed.

The interface represents the field with two feature sequences, \(C\) and \(S\), using the same partition into rectangular blocks and the same row-major block order. A single cell is treated as a \(1\times1\) block. At sequence position \(j\), a field encoder and spatial adapter produce a contextual feature for block \(j\) in \(C\), while a numerical encoder embeds the ordered scalar values of that same block in \(S\). The cross-attention modules form queries from the language hidden states, keys from \(C\), and values from both \(C\) and \(S\). Their residual updates pass through the remaining LLM layers before the vocabulary head predicts the next answer token.

\subsection{Grid-Aligned Field Representation}

\paragraph{Cell features and block organization.}
The convolutional field encoder \(F_\phi\) preserves the input grid dimensions and produces a feature \(F_\phi(X)_{r,c}\in\mathbb{R}^{d_E-1}\) at each cell. Concatenating the scalar value with this feature gives
\[
    z_{r,c}=[X_{r,c};F_\phi(X)_{r,c}]\in\mathbb{R}^{d_E}.
\]
To control the sequence length, we partition the grid into nonoverlapping blocks of height \(b_r\) and width \(b_c\), starting at the top-left cell. The positive integers \(b_r,b_c\) are design parameters fixed when constructing a model; the field dimensions \(m,n\) may vary across its inputs. Let \(b=b_rb_c\). There are
\[
    M=\left\lceil\frac{m}{b_r}\right\rceil
      \left\lceil\frac{n}{b_c}\right\rceil
\]
blocks, indexed in row-major order. Each block has \(b\) ordered positions, also in row-major order; we call these positions \emph{slots}. Let \(\mu_{j,a}\in\{0,1\}\) indicate whether slot \(a\) in block \(j\) lies within the field, and collect these indicators in \(\mu_j=(\mu_{j,1},\ldots,\mu_{j,b})^\top\). For a valid slot, \(z_{j,a}\) denotes the cell feature \(z_{r,c}\) at that slot's grid coordinates. Slots beyond the bottom or right boundary have \(z_{j,a}=0\).

We denote the spatial adapter's input vector for block \(j\) by \(e_j\). For \(b>1\), we concatenate the ordered cell features and the validity mask:
\[
    e_j=[\mu_{j,1}z_{j,1};\ldots;\mu_{j,b}z_{j,b};\mu_j].
\]
The mask distinguishes a padded slot from a cell whose value is zero. For \(b=1\), each block contains one cell, \(M=mn\), and we use \(e_j=z_{j,1}\) without appending the constant mask. Thus, writing \(e_j\in\mathbb{R}^{d_B}\), the input width is
\[
    d_B=\begin{cases}
        d_E,&b=1,\\
        b(d_E+1),&b>1.
    \end{cases}
\]

\paragraph{Spatial adapter.}
The spatial adapter uses self-attention to combine information across blocks and produces one contextual feature for each input block. It projects each \(e_j\) to width \(d_A\) and adds a fixed sinusoidal encoding \(\pi_j\in\mathbb{R}^{d_A}\) of the block's top-left row and column in the original grid:
\[
    a_j=W_{\mathrm{in}}e_j+b_{\mathrm{in}}+\pi_j.
\]
Stacking \(a_j^\top\) gives \(A\in\mathbb{R}^{M\times d_A}\). Transformer encoder layers~\citep{vaswani2017attention} then process the full sequence:
\[
    U=\operatorname{Transformer}(A),\qquad
    u_j=(U_{j,:})^\top.
\]
A local residual projection and LayerNorm produce
\[
    c_j=\operatorname{LN}
       (u_j+W_{\mathrm{res}}e_j+b_{\mathrm{res}}).
\]
Both \(W_{\mathrm{in}}\) and \(W_{\mathrm{res}}\) have shape \(d_A\times d_B\). The contextual sequence is \(C\in\mathbb{R}^{M\times d_A}\), with \(C_{j,:}=c_j^\top\). Its rows follow the input block order: Row \(j\) represents block \(j\), incorporating information from other blocks through self-attention.

\paragraph{Numerical encoder.}
The numerical encoder embeds the ordered scalar values within each block. Let \(v_j\in\mathbb{R}^{b}\) contain those values in the same slot order used for \(e_j\), with zeros in padded slots. For a fixed block shape, both \(v_j\) and the validity mask \(\mu_j\) have fixed length \(b\). The encoder \(f_\nu:\mathbb{R}^{b}\times\{0,1\}^{b}\rightarrow\mathbb{R}^{d_A}\), with trainable parameters \(\nu\), is shared across all blocks:
\[
    s_j=f_\nu(v_j,\mu_j)\in\mathbb{R}^{d_A}.
\]
For \(b=1\), 
the encoder embeds that scalar without appending the constant mask to its network input. Stacking \(s_j^\top\) gives the sequence of numerical features \(S\in\mathbb{R}^{M\times d_A}\). Each \(s_j\) describes values in the same block as \(c_j\). The numerical encoder combines values within a block, while the spatial adapter provides context across blocks.

\subsection{Field-Conditioned Cross-Attention}

Let \(T\) be the number of text positions processed in a forward pass, and let \(\widehat H_\ell\in\mathbb{R}^{T\times d_{\mathrm{LLM}}}\) be the hidden-state matrix after LLM layer \(\ell\). Each cross-attention module has width \(d_{\mathrm{att}}\) and \(n_h\) heads, with head width \(d_h=d_{\mathrm{att}}/n_h\). Its query, key, and value projections are
\begin{align*}
    Q_\ell&=\operatorname{LN}(\widehat H_\ell)W^Q_\ell+b^Q_\ell,\\
    K_\ell&=\operatorname{LN}(C)W^K_\ell+b^K_\ell,\\
    V_\ell&=\operatorname{LN}(C)W^{V,C}_\ell+b^{V,C}_\ell
           +SW^{V,S}_\ell.
\end{align*}
Here \(Q_\ell\in\mathbb{R}^{T\times d_{\mathrm{att}}}\) and \(K_\ell,V_\ell\in\mathbb{R}^{M\times d_{\mathrm{att}}}\).

Splitting these matrices into \(n_h\) heads gives standard scaled dot-product attention:
\[
    \operatorname{head}_{\ell,a}
    =\operatorname{softmax}\!\left(
       \frac{Q_{\ell,a}K_{\ell,a}^{\top}}{\sqrt{d_h}}
      \right)V_{\ell,a}.
\]
The softmax is taken over all \(M\) field positions. A gated residual updates the language hidden states:
\begin{equation}
    \begin{split}
    O_\ell&=\operatorname{Concat}(\operatorname{head}_{\ell,1},\ldots,
        \operatorname{head}_{\ell,n_h}),\\
    H_\ell&=\widehat H_\ell+\tanh(g_\ell)(O_\ell W^O_\ell+b^O_\ell).
    \end{split}
    \label{eq:full-grid-cross-attention}
\end{equation}
The output projection \(W^O_\ell\in\mathbb{R}^{d_{\mathrm{att}}\times d_{\mathrm{LLM}}}\) restores the LLM width, and \(g_\ell\) is a trainable scalar gate initialized to zero. The conditioned states \(H_\ell\) enter LLM layer \(\ell+1\). The zero-initialized gate preserves the pretrained language computation at initialization. Its sign can be absorbed by the learned output projection, so it controls the residual magnitude rather than imposing a fixed direction of influence.

During answer generation, \(C\) and \(S\) stay fixed for the input field, while the language hidden states change as the answer grows. The field encoder, spatial adapter, and numerical encoder are therefore evaluated once per field, and each new answer token attends to the resulting field features.

\subsection{Training Objectives}

We initialize the interface modules randomly and optimize their parameters while keeping the pretrained LLM fixed. For each training sample \((X_i,q_i,y_i)\), the interface computes \(C_i\) and \(S_i\), and the LLM processes the question followed by the target answer under teacher forcing. 

\paragraph{Answer-generation objective.}
Let \(\psi\) collect the trainable interface parameters, and let \(L_i\) count the answer tokens, including the end-of-sequence token. For generative question answering on a batch of \(B\) questions, the objective is
\[
    \mathcal L_{\mathrm{LM}}
    =-\frac{1}{B}\sum_{i=1}^{B}\frac{1}{L_i}
      \sum_{t=1}^{L_i}
      \log p_{\theta,\psi}(y_{i,t}\mid X_i,q_i,y_{i,<t}).
\]
The probability is normalized over the full LLM vocabulary. Averaging the token loss within each answer gives equal weight to questions with different answer lengths. This loss updates the field encoder, spatial adapter, numerical encoder, and all gated cross-attention parameters.

\paragraph{Auxiliary numerical reconstruction.}
To give the numerical encoder a direct objective for retaining its input values, a trainable linear predictor \(r_\zeta:\mathbb{R}^{d_A}\rightarrow\mathbb{R}^{b}\) reconstructs the ordered values from each \(s_{i,j}\). For fields with \(M_i\) blocks, the loss is
\begin{equation}
    \mathcal L_{\mathrm{value}}
    =\frac{\displaystyle\sum_{i,j,a}\mu_{i,j,a}\,
       \operatorname{Huber}_1\!\left(
         [r_\zeta(s_{i,j})]_a-v_{i,j,a}\right)}
      {\displaystyle\sum_{i,j,a}\mu_{i,j,a}}.
    \label{eq:value-loss}
\end{equation}
Both sums range over \(i=1,\ldots,B\), \(j=1,\ldots,M_i\), and \(a=1,\ldots,b\). Here \(\operatorname{Huber}_1\) is the unit-threshold Huber loss. The mask restricts reconstruction to cells present in the input. This objective updates the numerical encoder and auxiliary value predictor. The resulting generation objective is
\[
    \mathcal L=\mathcal L_{\mathrm{LM}}
                +\lambda_{\mathrm{value}}\mathcal L_{\mathrm{value}}.
\]
The predictor supplies training supervision; answer generation uses \(C\), \(S\), and the LLM vocabulary head.

\section{Experiments}
\label{sec:experiments}

We evaluate the interface through multiple-choice and generative question answering. These experiments use the same field interface with different answer formats. In the task descriptions, a \emph{region} is a rectangular area specified by the question, such as the area over which to compute a mean. Its location and size are independent of the blocks used by the interface to encode the field.

\paragraph{Shared architecture.}
The backbone is frozen Qwen2.5-14B-Instruct~\citep{qwen2025qwen25}. The field encoder supplies eight features per cell, including the input scalar. The spatial adapter has width 512, two Transformer layers, and eight heads. The numerical encoder has hidden width 128 and output width 512. Cross-attention modules use width 512 and eight heads after LLM layers 8, 20, and 32.

Both experiments train the interface for two epochs with AdamW, using learning rates \(5\times10^{-5}\) for interface weights and \(5\times10^{-4}\) for gates, and reconstruction weight \(\lambda_{\mathrm{value}}=0.01\).

\subsection{Multiple-Choice Question Answering}
\label{sec:mcqa}

This experiment tests spatial readout and numerical comparison by selecting among candidate answers. Table~\ref{tab:mc-tasks} defines the five tasks. The two point-value tasks select the closest numerical option; original-scale readout uses the normalization mean and scale supplied in the question. Point and region-mean comparisons have two choices; the other three tasks have four.

We use \(16\times16\) input fields from PDEBench~\citep{takamoto2022pdebench}, with separate simulation runs supplying training, validation, and test data. The interface is evaluated with \(1\times1\) blocks. Data construction and exact split counts are given in Supplementary Section D.1.

Supervision combines cross-entropy over candidate letters with answer-token prediction and a comparison loss between questions sharing a field and candidate set but varying the queried coordinates or their order. Numerical reconstruction uses the objective in Section~\ref{sec:method}. Supplementary Section D.2 gives the loss weights and full optimization settings.

At evaluation, the LLM scores the candidate answer letters and selects the highest-scoring choice. We report validation macro accuracy, weighting the five tasks equally. Uniform random guessing yields 35\% macro
accuracy. The checkpoint is selected by validation macro accuracy.

Table~\ref{tab:mc-results} compares the trained interface with native Qwen prompted with either the question alone or the field serialized as text. Both baselines use zero-shot prompting and score the same candidate letters. The trained interface achieves higher accuracy than serialized prompting on all five tasks, showing the benefit of learning a field-conditioned answering interface. To test whether the model uses the supplied field, we also keep the checkpoint and questions fixed while disabling the cross-attention residual, replacing the field by zeros, or supplying a mismatched field. The loss of accuracy under all three controls shows that the model relies on the matching numerical field to answer the questions.

\begin{table*}[t]
\centering
\small
\setlength{\tabcolsep}{3pt}
\begin{tabularx}{\linewidth}{@{}L{.18\linewidth}Yrrrrrr@{}}
\toprule
& & \multicolumn{2}{c}{Native Qwen} & \multicolumn{4}{c}{Interface} \\
\cmidrule(lr){3-4}\cmidrule(l){5-8}
Task & Requested answer & \shortstack{Question\\only} & \shortstack{Serialized\\field} & \shortstack{Matching\\field} & \shortstack{Residual\\disabled} & \shortstack{Zero\\field} & \shortstack{Mismatched\\field} \\
\midrule
Extreme-value quadrant & Quadrant containing the requested global maximum or minimum. & 24.33 & 49.65 & \textbf{98.15} & 24.33 & 25.17 & 25.27 \\
Standardized point value & Standardized value at a specified cell. & 29.82 & 67.43 & \textbf{90.01} & 29.62 & 35.56 & 32.02 \\
Point comparison & Which of two specified cells has the larger value. & 49.70 & 61.39 & \textbf{98.45} & 50.05 & 48.50 & 49.85 \\
Original-scale point value & Value at a specified cell in original units. & 29.77 & 28.22 & \textbf{77.27} & 29.62 & 36.16 & 34.97 \\
Region-mean comparison & Which of two specified regions has the larger mean. & 50.65 & 55.39 & \textbf{98.80} & 50.75 & 49.95 & 50.35 \\
\midrule
Macro average & & 36.85 & 52.42 & \textbf{92.54} & 36.87 & 39.07 & 38.49 \\
\bottomrule
\end{tabularx}
\caption{Multiple-choice tasks and accuracy (\%) on 10,010 questions. Native Qwen uses zero-shot prompting; serialized input contains the standardized field values. The interface columns share a checkpoint, with matching fields or the indicated controls. Macro accuracy weights the five tasks equally. Bold marks the highest accuracy in each row.}
\label{tab:mc-tasks}
\label{tab:mc-results}
\label{tab:field-controls}
\end{table*}

\subsection{Generative Question Answering}
\label{sec:generative-qa}

In this experiment, the model answers natural-language questions by generating the requested values or coordinates without candidate answers. Table~\ref{tab:query-results-main} defines the fourteen tasks, covering value readout, regional statistics, spatial localization, and operations on selected values or regions.

We use scalar fields from four simulation sources covering fluid flow, acoustic scattering, and reaction--diffusion~\citep{pdefoundry2data,ohana2024well}. Input heights and widths range independently from 1 to 128. Training and evaluation use separate simulation runs and different question templates. To test generalization to new input sizes, we exclude 20\% of height--width combinations from training. We refer to dimensions present in training as {seen shapes} and those excluded from training as {unseen shapes}; both groups are evaluated on new fields. The \(1\times1\) and \(2\times2\) block experiments use the same questions and fields. Supplementary Sections B.1--B.3 describe data construction and the splits.

Training uses the answer-generation and numerical-reconstruction objectives in Section~\ref{sec:method}. Supplementary Section B.4 gives the full optimization settings.

Answers are formatted as arrays of values or a row--column coordinate pair. Greedy decoding uses the full vocabulary. A numerical answer is correct when every requested value is within absolute tolerance 0.2 of its reference; threshold fractions use 0.02. Coordinates must match an optimum exactly, accepting ties. Reference values are computed from the standardized input field. We report test macro accuracy, weighting all fourteen tasks equally. Checkpoints are selected using validation macro accuracy on seen shapes. Output formatting and decoding limits are detailed in Supplementary Sections B.3--C.

Table~\ref{tab:query-results-main} compares the interfaces with frozen Qwen prompted with each field serialized as numerical text on 21,369 test questions. Native Qwen accuracy is reported over all questions, counting context-overflow requests as incorrect, and over questions whose prompts fit the input budget. Section~\ref{sec:answer-coverage} analyzes this difference; Supplementary Sections C and G provide detailed scores and evaluation settings.

\begin{table*}[!t]
\centering
\small
\setlength{\tabcolsep}{4pt}
\begin{tabularx}{\linewidth}{@{}lYrrrr@{}}
\toprule
& & \multicolumn{2}{c}{Interface} & \multicolumn{2}{c}{Native Qwen} \\
\cmidrule(lr){3-4}\cmidrule(l){5-6}
Query type & Requested answer & \(1\times1\) & \(2\times2\) & All & In-context \\
\midrule
Single point & Value at a specified cell. & \textbf{97.62} & 94.87 & 22.91 & 49.00 \\
Multiple points & Values at 2--32 ordered coordinates. & \textbf{78.39} & 70.40 & 4.99 & 14.61 \\
Line profile & Values along a horizontal or vertical line, with specified direction and stride. & \textbf{67.71} & 64.47 & 7.84 & 19.91 \\
Region values & Row-major values in a specified rectangle. & \textbf{78.54} & 72.39 & 7.38 & 25.00 \\
\midrule
Region mean & Mean of the selected region. & \textbf{99.39} & 99.33 & 20.50 & 43.87 \\
Region standard deviation & Population standard deviation of the selected region. & \textbf{99.07} & 98.93 & 22.88 & 50.66 \\
Region minimum & Minimum value in the selected region. & \textbf{96.70} & 96.35 & 24.43 & 52.13 \\
Region maximum & Maximum value in the selected region. & \textbf{96.73} & 95.72 & 25.52 & 55.69 \\
\midrule
Region argmin & Coordinates attaining the regional minimum. & \textbf{48.30} & 47.14 & 9.81 & 21.14 \\
Region argmax & Coordinates attaining the regional maximum. & \textbf{50.71} & 49.50 & 10.35 & 22.23 \\
Nearest-value location & Coordinates minimizing \(\lvert X_{r,c}-\tau\rvert\). & 15.87 & \textbf{17.03} & 7.09 & 15.25 \\
\midrule
Point difference & First specified point value minus the second. & \textbf{92.32} & 88.96 & 11.71 & 25.00 \\
Region-mean difference & First specified region mean minus the second. & \textbf{96.76} & \textbf{96.76} & 17.94 & 38.28 \\
Threshold fraction & Fraction of region values above \(\tau\). & \textbf{50.29} & 49.13 & 8.54 & 18.22 \\
\midrule
Macro average & & \textbf{76.31} & 74.35 & 14.42 & 32.21 \\
\bottomrule
\end{tabularx}
\caption{Generative tasks and test accuracy (\%) on 21,369 questions. The question specifies each spatial selection and any target \(\tau\). Array answers contain at most 32 values; statistical and localization regions contain at most 4,096 cells. Native Qwen uses serialized fields: All includes every test question; In-context excludes only prompts that exceed the input budget. The summary row weights the fourteen tasks equally. Bold marks the highest accuracy in each row, including ties.}
\label{tab:query-results-main}
\end{table*}

\begin{figure*}[!t]
\centering
\includegraphics[width=\linewidth]{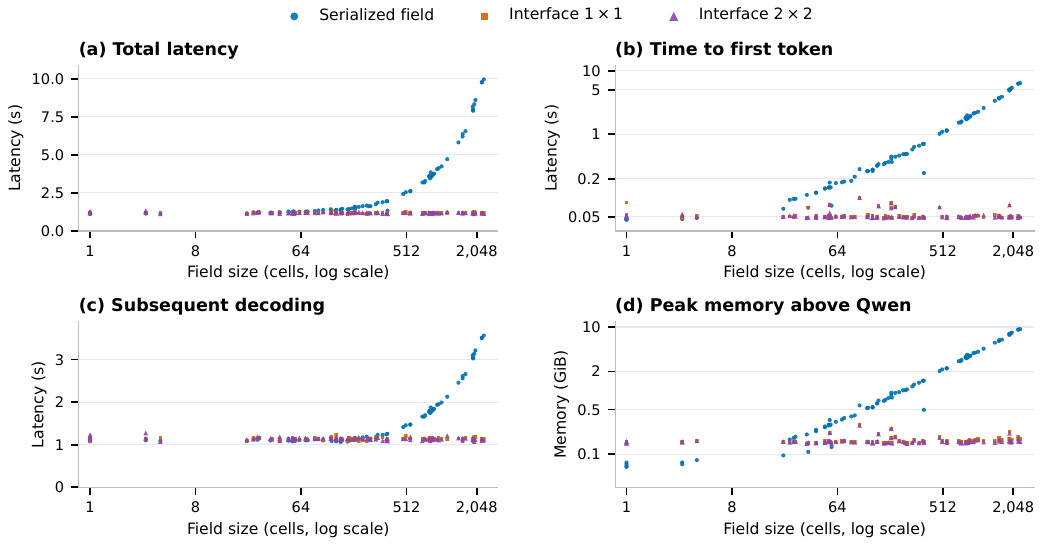}
\caption{Inference cost versus field size for 32 generated tokens. \textbf{(a)} Total latency: end-to-end time from an in-memory raw field to the decoded answer. \textbf{(b)} Time to first token: input processing and model computation before the first output token. \textbf{(c)} Subsequent decoding: time to generate the remaining 31 tokens. \textbf{(d)} Peak memory above Qwen: maximum allocated GPU memory minus the resident Qwen model allocation, including interface parameters, caches, and activations. Each point represents one of the same 85 questions evaluated by all methods, with latency averaged and memory maximized over three repetitions. All horizontal axes show the number of field cells on a log scale; panels (b) and (d) also use log vertical axes.}
\label{fig:efficiency}
\end{figure*}

\section{Analysis}
\label{sec:analysis}

\subsection{Field Shape and Block Size}

In the validation shape analysis, both block sizes yield similar accuracy on seen and unseen height--width combinations (Supplementary Section C). Excluding a grid size from training therefore does not produce a systematic accuracy drop within the evaluated range.

The block experiment tests whether several cells can share one feature position without substantially reducing answer accuracy. With \(2\times2\) blocks, each position represents up to four cells, shortening the field-feature sequence to approximately one quarter of its length with \(1\times1\) blocks. Macro accuracy decreases by 1.96 percentage points (Table~\ref{tab:query-results-main}). Thus, the interface can compress its spatial representation while preserving much of the information needed for numerical answering. Grouping more cells per block could similarly limit feature storage and attention costs as field dimensions grow, motivating larger blocks for substantially larger tensor fields.

\subsection{Input Coverage and Context Limits}
\label{sec:answer-coverage}

Text serialization makes input coverage depend on the number of tokens needed to express the field. With a configured context of 32,768 tokens and 256 tokens reserved for the answer, 12,001 of the 21,369 test questions (56.16\%) exceed the 32,512-token input budget and do not enter inference. The remaining 9,368 questions form the In-context subset.

The two Native Qwen columns in Table~\ref{tab:query-results-main} separate successful answering across the test set from accuracy on inputs that fit the context. Counting every test question gives 14.42\% macro accuracy; restricting each task's denominator to inputs that fit gives 32.21\%. The gap reflects the loss of input coverage caused by text serialization. On the same 9,368 in-context questions, the interfaces achieve 81.45\% and 78.08\% macro accuracy for \(1\times1\) and \(2\times2\) blocks, respectively (Supplementary Section C). The interface therefore supports numerical answering even where serialization fits within the context. Supplementary Section G gives the task-level counts and formulas.

\subsection{Generation Efficiency}
\label{sec:efficiency}

We compare the interface with native Qwen2.5-14B-Instruct prompted with the same field serialized as text. All methods use one A800 80\,GB GPU, BF16, and a fixed 32-token output. For both input routes, timing is end to end: It starts from an in-memory raw field and includes preprocessing, field encoding or text serialization, and answer generation. Memory is the allocated peak after subtracting the shared, measured Qwen resident allocation of 27.654\,GiB; interface parameters and inference state remain included. Supplementary Section F gives the full protocol, absolute memory peaks, and natural-stopping results.

Figure~\ref{fig:efficiency} shows that the cost of text serialization grows markedly with field size, while interface latency and memory remain comparatively stable across the measured questions. Serialization lengthens both the prompt processed before the first token and the text key/value cache read during subsequent decoding. The interface instead encodes the field separately and reuses its projected features through cross-attention.

Both interfaces complete all 120 sampled efficiency questions, including fields whose serialized prompts exceed the context limit. Figure~\ref{fig:efficiency} uses the 85 questions completed by all methods; Supplementary Section F reports coverage for the full sample.

\subsection{Limitations}

Grid alignment associates each numerical feature with a
location in the supplied field. Extending the interface to
numbers appearing in text would require linking each
quantity to its meaning in the surrounding text. Questions involving several fields similarly require field identities and their spatial or temporal relationships; the current formulation supplies one field per answer.

The interface learns how to use field features through question--answer supervision from selected simulation sources and numerical tasks. Transferring this ability to new physical systems, value distributions, and tasks without retraining for each application remains an open problem.

\section{Conclusion}

We introduced a grid-aligned interface that lets natural-language questions guide a frozen LLM's access to numerical values and spatial context. Multiple-choice and generative experiments demonstrate numerical answering through this interface, while the efficiency comparison shows the benefit of keeping fields outside the text sequence. Using \(2\times2\) blocks retains most of the measured accuracy with approximately one quarter of the field-feature positions, indicating compression potential for larger tensor fields. Together, these findings support a direct connection between numerical simulation data and language-based analysis through compact, spatially organized features.

\section*{Acknowledgments}

This work was supported by the Oil \& Gas -- National
Science and Technology Major Project
(Grant No. 2025ZD1401507) and by the National Natural
Science Foundation of China (NSFC) under Grant No. 72431001.

The authors used OpenAI's ChatGPT to assist with language editing. All AI-assisted revisions
were reviewed and verified by the authors.
The authors take full responsibility for the final
content of this paper.
\bibliography{references}

@inproceedings{li2021fno,
  author        = {Li, Zongyi and Kovachki, Nikola and Azizzadenesheli, Kamyar and Liu, Burigede and Bhattacharya, Kaushik and Stuart, Andrew and Anandkumar, Anima},
  title         = {Fourier Neural Operator for Parametric Partial Differential Equations},
  booktitle     = {International Conference on Learning Representations},
  year          = {2021},
  url           = {https://openreview.net/forum?id=c8P9NQVtmnO}
}

@article{lu2021deeponet,
  author        = {Lu, Lu and Jin, Pengzhan and Pang, Guofei and Zhang, Zhongqiang and Karniadakis, George Em},
  title         = {Learning Nonlinear Operators via {DeepONet} Based on the Universal Approximation Theorem of Operators},
  journal       = {Nature Machine Intelligence},
  volume        = {3},
  number        = {3},
  pages         = {218--229},
  year          = {2021},
  doi           = {10.1038/s42256-021-00302-5}
}

@inproceedings{pfaff2021mesh,
  author        = {Pfaff, Tobias and Fortunato, Meire and Sanchez-Gonzalez, Alvaro and Battaglia, Peter W.},
  title         = {Learning Mesh-Based Simulation with Graph Networks},
  booktitle     = {International Conference on Learning Representations},
  year          = {2021},
  url           = {https://arxiv.org/abs/2010.03409}
}

@article{lam2023graphcast,
  author        = {Lam, Remi and Sanchez-Gonzalez, Alvaro and Willson, Matthew and others},
  title         = {Learning Skillful Medium-Range Global Weather Forecasting},
  journal       = {Science},
  volume        = {382},
  number        = {6677},
  pages         = {1416--1421},
  year          = {2023},
  doi           = {10.1126/science.adi2336},
  url           = {https://doi.org/10.1126/science.adi2336}
}

@inproceedings{takamoto2022pdebench,
  author        = {Takamoto, Makoto and Praditia, Timothy and Leiteritz, Raphael and MacKinlay, Daniel and Alesiani, Francesco and Pfl{\"u}ger, Dirk and Niepert, Mathias},
  title         = {{PDEBench}: An Extensive Benchmark for Scientific Machine Learning},
  booktitle     = {Advances in Neural Information Processing Systems},
  volume        = {35},
  pages         = {1596--1611},
  year          = {2022},
  doi           = {10.52202/068431-0117},
  url           = {https://proceedings.neurips.cc/paper_files/paper/2022/hash/0a9747136d411fb83f0cf81820d44afb-Abstract-Datasets_and_Benchmarks.html}
}

@inproceedings{vaswani2017attention,
  author        = {Vaswani, Ashish and Shazeer, Noam and Parmar, Niki and Uszkoreit, Jakob and Jones, Llion and Gomez, Aidan N. and Kaiser, {\L}ukasz and Polosukhin, Illia},
  title         = {Attention Is All You Need},
  booktitle     = {Advances in Neural Information Processing Systems},
  volume        = {30},
  pages         = {5998--6008},
  year          = {2017},
  url           = {https://proceedings.neurips.cc/paper/2017/hash/3f5ee243547dee91fbd053c1c4a845aa-Abstract.html}
}

@inproceedings{brown2020gpt3,
  author        = {Brown, Tom and Mann, Benjamin and Ryder, Nick and others},
  title         = {Language Models are Few-Shot Learners},
  booktitle     = {Advances in Neural Information Processing Systems},
  volume        = {33},
  pages         = {1877--1901},
  year          = {2020},
  url           = {https://proceedings.neurips.cc/paper/2020/hash/1457c0d6bfcb4967418bfb8ac142f64a-Abstract.html}
}

@misc{achiam2023gpt4,
  author        = {{OpenAI}},
  title         = {{GPT-4} Technical Report},
  year          = {2023},
  eprint        = {2303.08774},
  archivePrefix = {arXiv},
  url           = {https://arxiv.org/abs/2303.08774}
}

@misc{qwen2025qwen25,
  author        = {Yang, An and Yang, Baosong and Zhang, Beichen and others},
  title         = {{Qwen2.5} Technical Report},
  year          = {2024},
  eprint        = {2412.15115},
  archivePrefix = {arXiv},
  url           = {https://arxiv.org/abs/2412.15115}
}

@inproceedings{wallace2019numbers,
  author        = {Wallace, Eric and Wang, Yizhong and Li, Sujian and Singh, Sameer and Gardner, Matt},
  title         = {Do {NLP} Models Know Numbers? Probing Numeracy in Embeddings},
  booktitle     = {Proceedings of the 2019 Conference on Empirical Methods in Natural Language Processing and the 9th International Joint Conference on Natural Language Processing ({EMNLP}-IJCNLP)},
  pages         = {5307--5315},
  year          = {2019},
  doi           = {10.18653/v1/D19-1534},
  url           = {https://aclanthology.org/D19-1534}
}

@inproceedings{spithourakis2018numeracy,
  author        = {Spithourakis, Georgios P. and Riedel, Sebastian},
  title         = {Numeracy for Language Models: Evaluating and Improving Their Ability to Predict Numbers},
  booktitle     = {Proceedings of the 56th Annual Meeting of the Association for Computational Linguistics (Volume 1: Long Papers)},
  pages         = {2104--2115},
  year          = {2018},
  doi           = {10.18653/v1/P18-1196},
  url           = {https://aclanthology.org/P18-1196}
}

@inproceedings{thawani2021survey,
  author        = {Thawani, Avijit and Pujara, Jay and Ilievski, Filip and Szekely, Pedro},
  title         = {Representing Numbers in {NLP}: A Survey and a Vision},
  booktitle     = {Proceedings of the 2021 Conference of the North American Chapter of the Association for Computational Linguistics: Human Language Technologies},
  pages         = {644--656},
  year          = {2021},
  doi           = {10.18653/v1/2021.naacl-main.53},
  url           = {https://aclanthology.org/2021.naacl-main.53}
}

@misc{jin2021numgpt,
  author        = {Jin, Zhihua and Jiang, Xin and Wang, Xingbo and Liu, Qun and Wang, Yong and Ren, Xiaozhe and Qu, Huamin},
  title         = {{NumGPT}: Improving Numeracy Ability of Generative Pre-Trained Models},
  year          = {2021},
  eprint        = {2109.03137},
  archivePrefix = {arXiv},
  url           = {https://arxiv.org/abs/2109.03137}
}

@inproceedings{golkar2023xval,
  author        = {Golkar, Siavash and Pettee, Mariel and Eickenberg, Michael and Bietti, Alberto and Cranmer, Miles and Krawezik, Geraud and Lanusse, Francois and McCabe, Michael and Ohana, Ruben and Parker, Liam Holden and {R{\'e}galdo-Saint Blancard}, Bruno and Tesileanu, Tiberiu and Cho, Kyunghyun and Ho, Shirley},
  title         = {{xVal}: A Continuous Number Encoding for Large Language Models},
  booktitle     = {NeurIPS 2023 Workshop on AI for Science: From Theory to Practice},
  year          = {2023},
  url           = {https://openreview.net/forum?id=KHDMZtoF4i}
}

@inproceedings{li2021prefix,
  author        = {Li, Xiang Lisa and Liang, Percy},
  title         = {Prefix-Tuning: Optimizing Continuous Prompts for Generation},
  booktitle     = {Proceedings of the 59th Annual Meeting of the Association for Computational Linguistics and the 11th International Joint Conference on Natural Language Processing (Volume 1: Long Papers)},
  pages         = {4582--4597},
  year          = {2021},
  doi           = {10.18653/v1/2021.acl-long.353},
  url           = {https://aclanthology.org/2021.acl-long.353}
}

@inproceedings{lester2021prompt,
  author        = {Lester, Brian and Al-Rfou, Rami and Constant, Noah},
  title         = {The Power of Scale for Parameter-Efficient Prompt Tuning},
  booktitle     = {Proceedings of the 2021 Conference on Empirical Methods in Natural Language Processing},
  pages         = {3045--3059},
  year          = {2021},
  doi           = {10.18653/v1/2021.emnlp-main.243},
  url           = {https://aclanthology.org/2021.emnlp-main.243}
}

@inproceedings{jaegle2022perceiver,
  author        = {Jaegle, Andrew and Borgeaud, Sebastian and Alayrac, Jean-Baptiste and others},
  title         = {Perceiver {IO}: A General Architecture for Structured Inputs \& Outputs},
  booktitle     = {International Conference on Learning Representations},
  year          = {2022},
  url           = {https://arxiv.org/abs/2107.14795}
}

@inproceedings{tsimpoukelli2021frozen,
  author        = {Tsimpoukelli, Maria and Menick, Jacob L and Cabi, Serkan and Eslami, S. M. Ali and Vinyals, Oriol and Hill, Felix},
  title         = {Multimodal Few-Shot Learning with Frozen Language Models},
  booktitle     = {Advances in Neural Information Processing Systems},
  volume        = {34},
  pages         = {200--212},
  year          = {2021},
  url           = {https://proceedings.neurips.cc/paper_files/paper/2021/hash/01b7575c38dac42f3cfb7d500438b875-Abstract.html}
}

@inproceedings{alayrac2022flamingo,
  author        = {Alayrac, Jean-Baptiste and Donahue, Jeff and Luc, Pauline and others},
  title         = {Flamingo: A Visual Language Model for Few-Shot Learning},
  booktitle     = {Advances in Neural Information Processing Systems},
  volume        = {35},
  pages         = {23716--23736},
  year          = {2022},
  doi           = {10.52202/068431-1723},
  url           = {https://proceedings.neurips.cc/paper_files/paper/2022/hash/960a172bc7fbf0177ccccbb411a7d800-Abstract-Conference.html}
}

@inproceedings{li2023blip2,
  author        = {Li, Junnan and Li, Dongxu and Savarese, Silvio and Hoi, Steven C. H.},
  title         = {{BLIP-2}: Bootstrapping Language-Image Pre-Training with Frozen Image Encoders and Large Language Models},
  booktitle     = {Proceedings of the 40th International Conference on Machine Learning},
  series        = {Proceedings of Machine Learning Research},
  volume        = {202},
  pages         = {19730--19742},
  year          = {2023},
  url           = {https://proceedings.mlr.press/v202/li23q.html}
}

@inproceedings{liu2023llava,
  author        = {Liu, Haotian and Li, Chunyuan and Wu, Qingyang and Lee, Yong Jae},
  title         = {Visual Instruction Tuning},
  booktitle     = {Advances in Neural Information Processing Systems},
  volume        = {36},
  pages         = {34892--34916},
  year          = {2023},
  doi           = {10.52202/075280-1516},
  url           = {https://proceedings.neurips.cc/paper/2023/hash/6dcf277ea32ce3288914faf369fe6de0-Abstract-Conference.html}
}

@inproceedings{girdhar2023imagebind,
  author        = {Girdhar, Rohit and El-Nouby, Alaaeldin and Liu, Zhuang and Singh, Mannat and Alwala, Kalyan Vasudev and Joulin, Armand and Misra, Ishan},
  title         = {{ImageBind}: One Embedding Space to Bind Them All},
  booktitle     = {Proceedings of the {IEEE/CVF} Conference on Computer Vision and Pattern Recognition},
  pages         = {15180--15190},
  year          = {2023},
  doi           = {10.1109/CVPR52729.2023.01457},
  url           = {https://openaccess.thecvf.com/content/CVPR2023/html/Girdhar_ImageBind_One_Embedding_Space_To_Bind_Them_All_CVPR_2023_paper.html}
}

@inproceedings{nie2023patchtst,
  author        = {Nie, Yuqi and Nguyen, Nam H. and Sinthong, Phanwadee and Kalagnanam, Jayant},
  title         = {A Time Series Is Worth 64 Words: Long-Term Forecasting with Transformers},
  booktitle     = {International Conference on Learning Representations},
  year          = {2023},
  url           = {https://openreview.net/forum?id=Jbdc0vTOcol}
}

@inproceedings{zhou2023gpt4ts,
  author        = {Zhou, Tian and Niu, Peisong and Wang, Xue and Sun, Liang and Jin, Rong},
  title         = {One Fits All: Power General Time Series Analysis by Pretrained {LM}},
  booktitle     = {Advances in Neural Information Processing Systems},
  volume        = {36},
  pages         = {43322--43355},
  year          = {2023},
  doi           = {10.52202/075280-1877},
  url           = {https://proceedings.neurips.cc/paper_files/paper/2023/hash/86c17de05579cde52025f9984e6e2ebb-Abstract-Conference.html}
}

@inproceedings{jin2024timellm,
  author        = {Jin, Ming and Wang, Shiyu and Ma, Lintao and Chu, Zhixuan and Zhang, James and Shi, Xiaoming and Chen, Pin-Yu and Liang, Yuxuan and Li, Yuan-Fang and Pan, Shirui and Wen, Qingsong},
  title         = {{Time-LLM}: Time Series Forecasting by Reprogramming Large Language Models},
  booktitle     = {International Conference on Learning Representations},
  pages         = {23857--23880},
  year          = {2024},
  url           = {https://proceedings.iclr.cc/paper_files/paper/2024/hash/680b2a8135b9c71278a09cafb605869e-Abstract-Conference.html}
}

@article{ansari2024chronos,
  author        = {Ansari, Abdul Fatir and Stella, Lorenzo and T{\"u}rkmen, Caner and others},
  title         = {Chronos: Learning the Language of Time Series},
  journal       = {Transactions on Machine Learning Research},
  year          = {2024},
  url           = {https://openreview.net/forum?id=gerNCVqqtR}
}

@inproceedings{goswami2024moment,
  author        = {Goswami, Mononito and Szafer, Konrad and Choudhry, Arjun and Cai, Yifu and Li, Shuo and Dubrawski, Artur},
  title         = {{MOMENT}: A Family of Open Time-Series Foundation Models},
  booktitle     = {Proceedings of the 41st International Conference on Machine Learning},
  series        = {Proceedings of Machine Learning Research},
  volume        = {235},
  pages         = {16115--16152},
  year          = {2024},
  url           = {https://proceedings.mlr.press/v235/goswami24a.html}
}

@inproceedings{radford2021clip,
  author        = {Radford, Alec and Kim, Jong Wook and Hallacy, Chris and others},
  title         = {Learning Transferable Visual Models from Natural Language Supervision},
  booktitle     = {Proceedings of the 38th International Conference on Machine Learning},
  series        = {Proceedings of Machine Learning Research},
  volume        = {139},
  pages         = {8748--8763},
  year          = {2021},
  url           = {https://proceedings.mlr.press/v139/radford21a.html}
}

@inproceedings{jia2021align,
  author        = {Jia, Chao and Yang, Yinfei and Xia, Ye and others},
  title         = {Scaling Up Visual and Vision-Language Representation Learning with Noisy Text Supervision},
  booktitle     = {Proceedings of the 38th International Conference on Machine Learning},
  series        = {Proceedings of Machine Learning Research},
  volume        = {139},
  pages         = {4904--4916},
  year          = {2021},
  url           = {https://proceedings.mlr.press/v139/jia21b.html}
}

@inproceedings{ethayarajh2019contextual,
  author        = {Ethayarajh, Kawin},
  title         = {How Contextual Are Contextualized Word Representations? Comparing the Geometry of {BERT}, {ELMo}, and {GPT-2} Embeddings},
  booktitle     = {Proceedings of the 2019 Conference on Empirical Methods in Natural Language Processing and the 9th International Joint Conference on Natural Language Processing ({EMNLP}-IJCNLP)},
  pages         = {55--65},
  year          = {2019},
  doi           = {10.18653/v1/D19-1006},
  url           = {https://aclanthology.org/D19-1006}
}

@inproceedings{yao2023react,
  author        = {Yao, Shunyu and Zhao, Jeffrey and Yu, Dian and Du, Nan and Shafran, Izhak and Narasimhan, Karthik and Cao, Yuan},
  title         = {{ReAct}: Synergizing Reasoning and Acting in Language Models},
  booktitle     = {International Conference on Learning Representations},
  year          = {2023},
  url           = {https://openreview.net/forum?id=WE_vluYUL-X}
}

@inproceedings{schick2023toolformer,
  author        = {Schick, Timo and Dwivedi-Yu, Jane and Dess{\`i}, Roberto and Raileanu, Roberta and Lomeli, Maria and Hambro, Eric and Zettlemoyer, Luke and Cancedda, Nicola and Scialom, Thomas},
  title         = {Toolformer: Language Models Can Teach Themselves to Use Tools},
  booktitle     = {Advances in Neural Information Processing Systems},
  volume        = {36},
  pages         = {68539--68551},
  year          = {2023},
  doi           = {10.52202/075280-2997},
  url           = {https://proceedings.neurips.cc/paper_files/paper/2023/hash/d842425e4bf79ba039352da0f658a906-Abstract-Conference.html}
}

@inproceedings{masry2022chartqa,
  author        = {Masry, Ahmed and Long, Do Xuan and Tan, Jia Qing and Joty, Shafiq and Hoque, Enamul},
  title         = {{ChartQA}: A Benchmark for Question Answering about Charts with Visual and Logical Reasoning},
  booktitle     = {Findings of the Association for Computational Linguistics: {ACL} 2022},
  pages         = {2263--2279},
  year          = {2022},
  doi           = {10.18653/v1/2022.findings-acl.177},
  url           = {https://aclanthology.org/2022.findings-acl.177}
}

@inproceedings{liu2022matcha,
  author        = {Liu, Fangyu and Piccinno, Francesco and Krichene, Syrine and Pang, Chenxi and Lee, Kenton and Joshi, Mandar and Altun, Yasemin and Collier, Nigel and Eisenschlos, Julian Martin},
  title         = {{MatCha}: Enhancing Visual Language Pretraining with Math Reasoning and Chart Derendering},
  booktitle     = {Proceedings of the 61st Annual Meeting of the Association for Computational Linguistics (Volume 1: Long Papers)},
  pages         = {12756--12770},
  year          = {2023},
  doi           = {10.18653/v1/2023.acl-long.714},
  url           = {https://aclanthology.org/2023.acl-long.714}
}

@inproceedings{liu2022deplot,
  author        = {Liu, Fangyu and Eisenschlos, Julian Martin and Piccinno, Francesco and Krichene, Syrine and Pang, Chenxi and Lee, Kenton and Joshi, Mandar and Chen, Wenhu and Collier, Nigel and Altun, Yasemin},
  title         = {{DePlot}: One-Shot Visual Language Reasoning by Plot-to-Table Translation},
  booktitle     = {Findings of the Association for Computational Linguistics: {ACL} 2023},
  pages         = {10381--10399},
  year          = {2023},
  doi           = {10.18653/v1/2023.findings-acl.660},
  url           = {https://aclanthology.org/2023.findings-acl.660}
}

@article{crameri2020misuse,
  author        = {Crameri, Fabio and Shephard, Grace E. and Heron, Philip J.},
  title         = {The Misuse of Colour in Science Communication},
  journal       = {Nature Communications},
  volume        = {11},
  number        = {1},
  eid           = {5444},
  year          = {2020},
  doi           = {10.1038/s41467-020-19160-7},
  url           = {https://doi.org/10.1038/s41467-020-19160-7}
}

@inproceedings{ohana2024well,
  author        = {Ohana, Ruben and McCabe, Michael and Meyer, Lucas and Morel, Rudy and Agocs, Fruzsina J. and Beneitez, Miguel and Berger, Marsha and Burkhart, Blakesley and Dalziel, Stuart B. and Fielding, Drummond B. and others},
  title         = {The {Well}: A Large-Scale Collection of Diverse Physics Simulations for Machine Learning},
  booktitle     = {Advances in Neural Information Processing Systems},
  volume        = {37},
  pages         = {44989--45037},
  year          = {2024},
  doi           = {10.52202/079017-1430},
  url           = {https://proceedings.neurips.cc/paper_files/paper/2024/hash/4f9a5acd91ac76569f2fe291b1f4772b-Abstract-Datasets_and_Benchmarks_Track.html}
}

@misc{pdefoundry2data,
  author        = {{functoreality}},
  title         = {{PDEFoundry-2}: Pretraining Dataset for {2D PDE} Foundation Models},
  year          = {n.d.},
  url           = {https://github.com/functoreality/pdefoundry-2},
  howpublished  = {GitHub repository. \url{https://github.com/functoreality/pdefoundry-2}},
  note          = {Accessed December 9, 2026}
}

@inproceedings{sun2024test,
  author        = {Sun, Chenxi and Li, Hongyan and Li, Yaliang and Hong, Shenda},
  title         = {{TEST}: Text Prototype Aligned Embedding to Activate {LLM}'s Ability for Time Series},
  booktitle     = {International Conference on Learning Representations},
  pages         = {37854--37881},
  year          = {2024},
  url           = {https://proceedings.iclr.cc/paper_files/paper/2024/hash/a4352e2c9d93582898a2a20e1f514e8f-Abstract-Conference.html}
}

@inproceedings{yen2024cepe,
  author        = {Yen, Howard and Gao, Tianyu and Chen, Danqi},
  title         = {Long-Context Language Modeling with Parallel Context Encoding},
  booktitle     = {Proceedings of the 62nd Annual Meeting of the Association for Computational Linguistics (Volume 1: Long Papers)},
  pages         = {2588--2610},
  year          = {2024},
  doi           = {10.18653/v1/2024.acl-long.142}
}
\clearpage
\appendix
\raggedbottom
\section*{Supplementary Material}
\section{Field Representation Details}
\label{app:representation}

\subsection{Cell Features and Block Indexing}

The field encoder consists of a \(3\times3\) convolution from one to 32 channels, GroupNorm with eight groups, GELU, and a \(1\times1\) convolution producing seven channels. The first convolution has stride one and padding one. Concatenating the input scalar with the seven learned channels gives \(z_{r,c}\in\mathbb{R}^{8}\) at every cell.

For a block of height \(b_r\) and width \(b_c\), write \(b=b_rb_c\), \(m_b=\lceil m/b_r\rceil\), and \(n_b=\lceil n/b_c\rceil\). The block indexed by \((u,v)\), with \(1\leq u\leq m_b\) and \(1\leq v\leq n_b\), has sequence index
\[
    j=(u-1)n_b+v
\]
and top-left cell \((r_j,c_j)=((u-1)b_r+1,(v-1)b_c+1)\). Its slot \(a\in\{1,\ldots,b\}\) corresponds to
\begin{align*}
    r(j,a)&=r_j+\left\lfloor\frac{a-1}{b_c}\right\rfloor,\\
    c(j,a)&=c_j+((a-1)\bmod b_c).
\end{align*}
The validity mask is \(\mu_{j,a}=1\) when \(r(j,a)\leq m\) and \(c(j,a)\leq n\), and zero otherwise. Features and values are zero-padded at invalid slots before forming the block vectors.

For the block shapes evaluated in our experiments, the input \(e_j\) has width \(d_B=8\) for \(1\times1\) blocks and \(d_B=36\) for \(2\times2\) blocks, where the latter includes four validity indicators. The input and residual projections have shape \(512\times d_B\).

\subsection{Spatial Adapter and Position Encoding}

The spatial adapter uses width \(d_A=512\) and two pre-normalized Transformer encoder layers, each with eight self-attention heads, feed-forward width \(4d_A=2048\), and GELU activation.

The position encoding follows the sinusoidal construction of \citet{vaswani2017attention}, applied separately to row and column coordinates. The implementation allocates 256 channels to each axis. For a zero-based coordinate \(p\), the axis encoding is
\begin{align*}
    \gamma(p)_{2k+1}&=\sin(p\,\omega_k),\\
    \gamma(p)_{2k+2}&=\cos(p\,\omega_k),\\
    \omega_k&=10000^{-k/127},\quad k=0,\ldots,127.
\end{align*}
The block encoding is
\[
    \pi_j=[\gamma(r_j-1);\gamma(c_j-1)].
\]

\subsection{Numerical Encoder and Value Predictor}

The numerical encoder applies a fixed transformation to each scalar, then a trainable two-layer network to the ordered block. For a scalar \(x\), define
\[
\begin{split}
    \chi(x)=[{}&x;\tanh(x);|x|;\operatorname{sign}(x);\\
              &\sin(\pi x);\sin(2\pi x);\sin(4\pi x);\sin(8\pi x);\\
              &\cos(\pi x);\cos(2\pi x);\cos(4\pi x);\cos(8\pi x)].
\end{split}
\]
For \(b>1\), the network input for block \(j\) is
\[
    t_j=[\mu_{j,1}\chi(v_{j,1});\ldots;\mu_{j,b}\chi(v_{j,b});
         \mu_{j,1};\ldots;\mu_{j,b}].
\]
The mask multiplies the transformed features, so a padded slot contributes zeros to every feature, including the cosine terms. The numerical feature vector is
\[
    s_j=W_2\operatorname{GELU}(W_1t_j+b_1)+b_2.
\]
For \(b=1\), the input is \(t_j=\chi(v_{j,1})\), with the constant mask omitted. In the evaluated configurations, \(W_1\in\mathbb{R}^{128\times12}\) for \(1\times1\) blocks and \(W_1\in\mathbb{R}^{128\times52}\) for \(2\times2\) blocks. In both cases, \(W_2\in\mathbb{R}^{512\times128}\).

The auxiliary value predictor is a linear layer
\[
    r_\zeta(s_j)=W_{\mathrm{pred}}s_j+b_{\mathrm{pred}}\in\mathbb{R}^{b}.
\]
Training uses the masked reconstruction loss in Eq.~\ref{eq:value-loss}.

\section{Data and Implementation Details}
\label{app:data}

\subsection{Multi-Source Corpus}

A \emph{crop} is a contiguous rectangular subarray sampled from a source simulation field to form an experimental input. Table~\ref{tab:sources} gives the simulation sources and crop allocations. INS-Tracer comes from the PDEFoundry-2 adaptation release~\citep{pdefoundry2data}; acoustic scattering, Euler, and Gray--Scott come from The Well~\citep{ohana2024well}. A crop is sampled from one scalar variable at one stored time, or from a time-independent field.

The corpus contains 4,685,677 training questions and 22,483 validation questions; the test evaluation uses 21,369 questions (Section~\ref{app:native-generation}). Validation comprises 16,757 numerical-answer questions and 5,726 coordinate-answer questions.

\begin{table*}[t]
\centering
\small
\begin{tabularx}{\linewidth}{@{}lYrrr@{}}
\toprule
Source & Scalar variables & Source grid & Train crops & Crops per eval. split \\
\midrule
INS-Tracer & Velocity components \(u,v\); tracer \(b\) & \(128\times128\) & 32,768 & 512 \\
Acoustic scattering & Pressure, density, sound speed, velocity components & \(256\times256\) & 65,536 & 512 \\
Euler open boundaries & Density, pressure, energy, momentum components & \(512\times512\) & 262,144 & 512 \\
Gray--Scott & Concentrations \(A,B\) & \(128\times128\) & 65,536 & 512 \\
\midrule
Total & & & 425,984 & 2,048 \\
\bottomrule
\end{tabularx}
\caption{Crop allocations for multi-source QA. The final column is the allocation to each of validation and test. The source grid is the original simulation resolution; all input crops have heights and widths from 1 to 128.}
\label{tab:sources}
\end{table*}

The INS-Tracer file is \path{dedalus_v5.1_Baseline2D_INSTracer_icA_noP_db1_nu0.001D0.01_seed0.hdf5}. It contains 1,000 trajectories and 101 times for each of \path{sol/u}, \path{sol/v}, and \path{sol/b}. A seeded permutation gives 800/100/100 training/validation/test trajectories. The Well sources retain their official split assignments. Their identifiers and pinned revisions are:
\begin{itemize}
\item \path{acoustic_scattering_inclusions}, revision \texttt{c17cd1d16fd351594cce}\allowbreak\texttt{a628e575650b404c4a91}.
\item \path{euler_multi_quadrants_openBC}, revision \texttt{84e3eb65faf286533714}\allowbreak\texttt{295515caf9b99b4717a7}.
\item \path{gray_scott_reaction_diffusion}, revision \texttt{913ef5679d5c4b4ccd6f}\allowbreak\texttt{cd52c055509dfbf190f9}.
\end{itemize}
The source inventory comprises the selected complete INS-Tracer file and all HDF5 files under the three pinned releases' \path{data/} directories.

Within each source and scalar variable, sampling cycles through available trajectories before repeating them. Dynamic fields cycle through times using a seeded offset and a stride coprime to the number of stored times. Locations are uniform among positions where the rectangle fits. Crop records retain source file, trajectory, variable, time when applicable, top-left location, and shape; duplicate crop references are rejected.

\subsection{Normalization and Shape Partition}

For an original crop \(X^{\mathrm{orig}}\) with mean \(\mu_X\) and population standard deviation \(\sigma_X\), the stored field is
\[
X=\operatorname{FP16}\left(\frac{X^{\mathrm{orig}}-\mu_X}{\sigma_X+10^{-6}}\right).
\]
Reference answers use these stored values, with reductions computed in double precision. Constant crops, including single cells, become zero and remain in the corpus.

Of the 16,384 integer shapes, a seeded permutation assigns 3,276 to the unseen-shape set. Boundary shapes \((1,1)\), \((1,128)\), \((128,1)\), and \((128,128)\) remain in the training pool and are sampled for every scalar variable. Evaluation includes these boundary shapes and then alternates between unseen and seen shapes. Both groups use trajectories excluded from training.

\subsection{Queries and Wording}

We construct each example from a \emph{query specification}: The selected cells or regions and the operation applied to their values. Executing the specification on the stored standardized field produces the reference answer; rendering it produces the natural-language question.

Table~\ref{tab:query-results-main} defines the fourteen tasks. Mean and standard-deviation queries use proper subregions, as do both operands of region-mean differences, making the requested statistic depend on the selection after crop standardization. Statistical and localization regions contain at most 4,096 cells. Rectangle heights are sampled first, followed by a width satisfying the field and area bounds. Nearest-value and threshold questions round the target to one decimal place before computing the reference.

The sampler groups query types as value reads, localization, aggregation, and composition, with respective weights 4, 3, 2, and 1. Here composition means point differences, region-mean differences, and threshold fractions. At each draw, a category's weight is divided equally among its remaining feasible types. Up to eleven types are selected without replacement per crop.

Numerical target arrays use one decimal place; threshold fractions use three. Coordinate targets contain an integer row--column pair, with all tied optima retained for scoring. Array order follows the question. Training questions use templates phrased as direct instructions, interrogative questions, region-first descriptions, or coordinate-tuple descriptions. Validation templates describe intervals; test templates describe relative positions with explicit row and column references. Each query specification is rendered once using a template assigned to its split. Grid dimensions and the question enter Qwen's native chat template.

\begin{figure*}[t]
\centering
\begin{minipage}{.76\linewidth}
\begingroup
\input{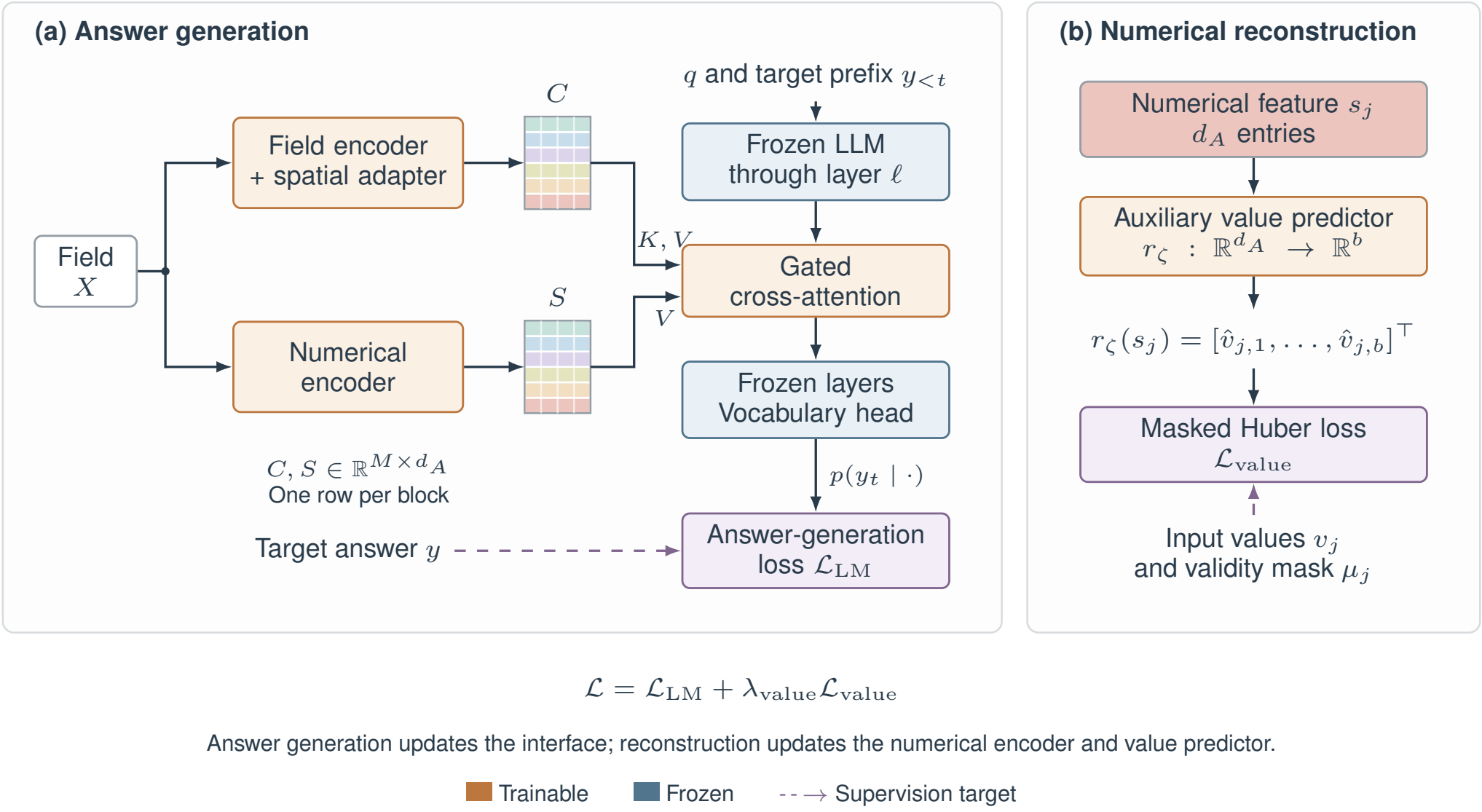}
\resizebox{\linewidth}{!}{%
\begin{tikzpicture}[x=1cm,y=1cm,font=\sffamily\fontsize{7}{8}\selectfont,text=ink,
  figlabel/.append style={font=\sffamily\fontsize{7}{8}\selectfont},
  figsmall/.append style={font=\sffamily\fontsize{6}{7}\selectfont},
  paneltitle/.append style={font=\sffamily\bfseries\fontsize{7}{8}\selectfont}]
\path[use as bounding box] (-.05,0) rectangle (13.95,7.7);
\draw[panel] (0,1.72) rectangle (9.40,7.65);
\draw[panel] (9.64,1.72) rectangle (13.9,7.65);
\node[paneltitle] at (.18,7.36) {(a) Answer generation};
\node[paneltitle] at (9.82,7.36) {(b) Numerical reconstruction};
\node[paperbox,text width=.75cm] (field) at (.78,5.12) {Field\\$X$};
\node[trainbox,text width=1.95cm,minimum height=.85cm] (context) at (3.25,6.14) {Field encoder\\+ spatial adapter};
\node[trainbox,text width=1.95cm,minimum height=.85cm] (numeric) at (3.25,4.22) {Numerical\\encoder};
\draw[flow] (field.east)--(1.53,5.12)|-(context.west);
\draw[flow] (1.53,5.12)|-(numeric.west);
\fill[ink] (1.53,5.12) circle (1.1pt);
\fieldmatrix{4.91}{5.705}{.62}
\fieldmatrix{4.91}{3.785}{.62}
\node[figlabel] at (5.22,6.80) {$C$};
\node[figlabel] at (5.22,4.88) {$S$};
\draw[flow] (context)--(4.91,6.14);
\draw[flow] (numeric)--(4.91,4.22);
\node[figsmall,align=center] at (3.35,3.15) {$C,S\in\mathbb{R}^{M\times d_A}$\\One row per block};
\node[figlabel,align=center] (text) at (7.65,6.96) {$q$ and target prefix $y_{<t}$};
\node[frozenbox,text width=2.30cm] (before) at (7.65,6.15) {Frozen LLM\\through layer $\ell$};
\node[trainbox,text width=2.30cm] (cross) at (7.65,5.03) {Gated\\cross-attention};
\node[frozenbox,text width=2.30cm] (after) at (7.65,3.91) {Frozen layers\\Vocabulary head};
\node[lossbox,text width=2.30cm] (lm) at (7.65,2.49) {Answer-generation\\loss $\mathcal L_{\mathrm{LM}}$};
\draw[flow] (text.south)--(before.north);
\draw[flow] (before.south)--(cross.north);
\draw[flow] (cross.south)--(after.north);
\draw[flow] (after)--node[figsmall,right] {$p(y_t\mid\cdot)$} (lm);
\draw[flow] (5.53,6.14)--(5.94,6.14)|-node[pos=.83,figsmall,above] {$K,V$} ([yshift=1.5mm]cross.west);
\draw[flow] (5.53,4.22)--(5.94,4.22)|-node[pos=.83,figsmall,below] {$V$} ([yshift=-1.5mm]cross.west);
\node[figlabel] (target) at (3.25,2.49) {Target answer $y$};
\draw[targetflow] (target)--(lm.west);
\node[paperbox,fill=blocksix,text width=3.05cm] (sj) at (11.77,6.55) {Numerical feature $s_j$\\$d_A$ entries};
\node[trainbox,text width=3.05cm] (pred) at (11.77,5.45) {Auxiliary value predictor\\$r_\zeta:\mathbb{R}^{d_A}\to\mathbb{R}^b$};
\draw[flow] (sj)--(pred);
\node[figlabel] (hat) at (11.77,4.48) {$r_\zeta(s_j)=[\hat v_{j,1},\ldots,\hat v_{j,b}]^\top$};
\node[lossbox,text width=3.05cm] (val) at (11.77,3.49) {Masked Huber loss\\$\mathcal L_{\mathrm{value}}$};
\node[figlabel,align=center] (targetv) at (11.77,2.44) {Input values $v_j$\\and validity mask $\mu_j$};
\draw[flow] (pred)--(hat);
\draw[flow] (hat)--(val);
\draw[targetflow] (targetv)--(val);
\node[figlabel] at (6.95,1.19) {$\displaystyle \mathcal L=\mathcal L_{\mathrm{LM}}+\lambda_{\mathrm{value}}\mathcal L_{\mathrm{value}}$};
\node[figsmall,align=center] at (6.95,.66) {Answer generation updates the interface; reconstruction updates the numerical encoder and value predictor.};
\node[figsmall] at (6.95,.20) {\textcolor{trainstroke}{\rule{7pt}{5pt}}\ Trainable\qquad\textcolor{freezestroke}{\rule{7pt}{5pt}}\ Frozen\qquad\textcolor{lossstroke}{-\,-\,$\rightarrow$}\ Supervision target};
\end{tikzpicture}%
}
\endgroup
\end{minipage}
\caption{Training for generative question answering. Teacher-forced answer generation trains the interface through the frozen LLM. The value predictor reconstructs each block's ordered scalars from its numerical feature, with valid cells selected by the mask. Orange modules are trainable, blue modules are frozen, and dashed arrows indicate targets.}
\label{fig:training}
\end{figure*}

\subsection{Optimization and Decoding}
\label{app:training}

Table~\ref{tab:optimization} lists the optimization settings. AdamW uses \((\beta_1,\beta_2)=(0.9,0.999)\) and \(\epsilon=10^{-8}\). Weight decay applies to matrix parameters; biases, normalization parameters, and scalar gates receive no weight decay. Matrix parameter groups use linear warmup followed by cosine decay. Gates skip warmup and share the subsequent decay schedule.

\begin{table}[ht]
\centering
\small
\begin{tabularx}{\linewidth}{@{}Yr@{}}
\toprule
Setting & Value \\
\midrule
Training epochs / maximum global batch & 2 / 48 \\
Interface / gate learning rate & \(5\times10^{-5}\) / \(5\times10^{-4}\) \\
Matrix weight decay & \(10^{-4}\) \\
Warmup / final learning-rate multiplier & 0.03 / 0.2 \\
Gradient norm clipping & 1.0 \\
Numerical reconstruction weight & 0.01 \\
Prompt / answer token limits & 2,048 / 256 \\
Dropout & 0 \\
Arithmetic & BF16 mixed precision \\
\bottomrule
\end{tabularx}
\caption{Optimization settings shared by the two multi-source runs.}
\label{tab:optimization}
\end{table}

Each global batch contains one input shape and at most 48 questions; final batches for a shape may be smaller. Loss is averaged over questions in the global batch; prompt positions contribute no target loss. One epoch comprises 104,285 updates; both runs complete 208,570 updates and 9,371,354 question presentations. Seed 42 controls model initialization and order. Seeds 20261020 and 20260905 control data generation and the INS-Tracer trajectory partition, respectively; the shape partition uses 20261020. Validation is recorded every 8,192 updates and at training completion. Both selected checkpoints are at update 204,800 under the seen-shape selection rule.

Generation stops at an end-of-sequence token or the 256-token limit. Evaluation batch-size limits are 1 and 16 for the \(1\times1\) and \(2\times2\) runs, respectively.

\section{Detailed Generation Results}
\label{app:validation-results}

A prediction must parse as one JSON array of the required length with finite entries. Coordinate outputs also require integer indices within the input. Malformed arrays, incorrect lengths, and token-limit truncations count as incorrect. Numerical scoring compares with unrounded references from stored fields, using the main-paper tolerances. The valid-array rate measures compliance with format, length, and termination requirements.

Table~\ref{tab:validation-aggregates} reports test aggregate scores, and Table~\ref{tab:task-results} compares all three methods on the 21,369 test questions and on their shared in-context subset.

The validation shape analysis in Table~\ref{tab:main-results} evaluates dimensions present in training and those excluded from training, using new fields in both groups.

\begin{table}[!htb]
\centering
\small
\begin{tabularx}{\linewidth}{@{}Yrrr@{}}
\toprule
Block shape & All shapes & Seen & Unseen \\
\midrule
\(1\times1\) & 76.32 & 76.06 & 76.59 \\
\(2\times2\) & 74.23 & 74.00 & 74.46 \\
\bottomrule
\end{tabularx}
\caption{Validation answer accuracy (\%) on 22,483 questions for the evaluated block sizes. Each macro average gives equal weight to the fourteen query types. Checkpoints are selected by macro accuracy on seen shapes.}
\label{tab:main-results}
\end{table}

\begin{figure*}[!t]
\centering
\includegraphics[width=.75\linewidth]{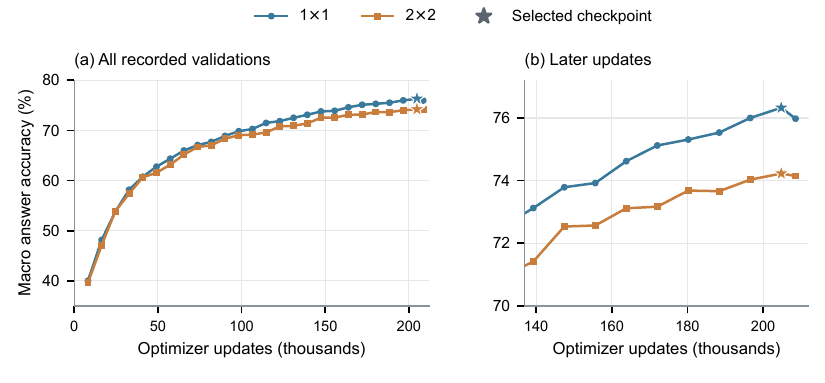}
\caption{Validation convergence over fourteen query types. Left: all recorded evaluations. Right: later updates. Stars mark the checkpoints selected by macro accuracy on seen shapes.}
\label{fig:validation-curves}
\end{figure*}

\begin{table*}[!t]
\centering
\small
\begin{tabularx}{\linewidth}{@{}Yrrr@{}}
\toprule
Block shape & All queries & Numerical queries & Valid rate \\
\midrule
\(1\times1\) & 76.31 & 86.68 & 99.97 \\
\(2\times2\) & 74.35 & 84.30 & 99.93 \\
\bottomrule
\end{tabularx}
\caption{Test aggregates (\%). Accuracy is the macro average across query types. Numerical queries comprise eleven types and 15,677 questions; all queries comprise fourteen types and 21,369 questions. Valid rate measures compliance with the output requirements.}
\label{tab:validation-aggregates}
\end{table*}

\begin{table*}[!t]
\centering
\small
\setlength{\tabcolsep}{4pt}
\begin{tabularx}{\linewidth}{@{}Yrrrrrrrr@{}}
\toprule
& \multicolumn{4}{c}{Test questions} & \multicolumn{4}{c}{In-context questions} \\
\cmidrule(lr){2-5}\cmidrule(l){6-9}
Task & \(N\) & \(1\times1\) & \(2\times2\) & Native & \(N\) & \(1\times1\) & \(2\times2\) & Native \\
\midrule
Single point & 1929 & 97.62 & 94.87 & 22.91 & 902 & 98.67 & 96.34 & 49.00 \\
Multiple points & 1564 & 78.39 & 70.40 & 4.99 & 534 & 89.33 & 76.03 & 14.61 \\
Line profile & 1697 & 67.71 & 64.47 & 7.84 & 668 & 75.90 & 67.81 & 19.91 \\
Region values & 1463 & 78.54 & 72.39 & 7.38 & 432 & 88.66 & 75.93 & 25.00 \\
Region mean & 1483 & 99.39 & 99.33 & 20.50 & 693 & 99.42 & 99.42 & 43.87 \\
Region standard deviation & 1499 & 99.07 & 98.93 & 22.88 & 677 & 99.56 & 99.26 & 50.66 \\
Region minimum & 1453 & 96.70 & 96.35 & 24.43 & 681 & 96.77 & 96.48 & 52.13 \\
Region maximum & 1497 & 96.73 & 95.72 & 25.52 & 686 & 97.96 & 97.23 & 55.69 \\
Region argmin & 1886 & 48.30 & 47.14 & 9.81 & 875 & 60.57 & 57.83 & 21.14 \\
Region argmax & 1903 & 50.71 & 49.50 & 10.35 & 886 & 64.56 & 61.96 & 22.23 \\
Nearest-value location & 1903 & 15.87 & 17.03 & 7.09 & 885 & 24.41 & 26.10 & 15.25 \\
Point difference & 1042 & 92.32 & 88.96 & 11.71 & 488 & 95.08 & 90.57 & 25.00 \\
Region-mean difference & 1020 & 96.76 & 96.76 & 17.94 & 478 & 97.07 & 96.23 & 38.28 \\
Threshold fraction & 1030 & 50.29 & 49.13 & 8.54 & 483 & 52.38 & 51.97 & 18.22 \\
\midrule
Macro / total counts & 21,369 & 76.31 & 74.35 & 14.42 & 9,368 & 81.45 & 78.08 & 32.21 \\
\bottomrule
\end{tabularx}
\caption{Test accuracy (\%) on identical question IDs for all methods. The right-hand panel uses the same 9,368 questions whose serialized prompts fit the context. Macro accuracy weights tasks equally.}
\label{tab:task-results}
\end{table*}

\clearpage
\twocolumn[{\begin{minipage}{\textwidth}
\centering
\small
\setlength{\tabcolsep}{4pt}
\begin{tabularx}{\linewidth}{@{}Yrrrrrr@{}}
\toprule
Method & Macro & Quadrant & Std. point & Point compare & Orig. point & Region compare \\
\midrule
Frozen LLM, question only & 36.33 & 25.32 & 29.39 & 49.35 & 27.61 & 49.95 \\
Frozen LLM, serialized field & 53.11 & 47.17 & 70.21 & 63.46 & 27.71 & 57.00 \\
Initialized interface, mismatched field & 38.09 & 26.71 & 34.06 & 49.55 & 33.27 & 46.87 \\
Initialized interface, matching field & 90.39 & 96.13 & 89.37 & 97.42 & 71.10 & 97.91 \\
\bottomrule
\end{tabularx}
\captionof{table}{PDEBench test comparison on 5,035 questions. Accuracy is in percent. The two frozen-LLM baselines use zero-shot prompting; the interface uses alignment and prefix initialization. Serialized fields contain the same stored standardized values.}
\label{tab:pde-test}
\medskip
\end{minipage}}]

\section{Controlled PDEBench Experiment}
\label{app:mcqa}

\subsection{Data and Task Construction}
\label{app:mcqa-data}

The multiple-choice protocol uses the PDEBench two-dimensional compressible Navier--Stokes dataset~\citep{takamoto2022pdebench}, specifically \path{2D_CFD_Turb_M0.1_Eta1e-08_Zeta1e-08_periodic_512_Train.hdf5}. The source contains 1,000 trajectories, each with 21 stored times on a \(512\times512\) grid. Its four scalar variables are the two velocity components, density, and pressure. Each input is a \(16\times16\) crop from one variable at one time. Trajectories are partitioned before crops are sampled; the 800/100/100 training/validation/test trajectories are disjoint. Table~\ref{tab:mc-data} records the exact question counts.

\begin{table}[ht]
\centering
\small
\begin{tabularx}{\linewidth}{@{}Yrrr@{}}
\toprule
 & Training & Validation & Test \\
\midrule
Trajectories & 800 & 100 & 100 \\
Questions & 143,721 & 10,010 & 5,035 \\
\bottomrule
\end{tabularx}
\caption{Data partitions for multiple-choice QA. The same QA files are used by the two training configurations compared below.}
\label{tab:mc-data}
\end{table}

Crops use the normalization in Section~B.2, with mean \(\mu_X\), scale \(s_X=\sigma_X+10^{-6}\), and FP16 storage. Let \(\bar\mu_X,\bar s_X\) denote the values parsed from the normalization statistics displayed in a point-value question. Standardized and original-scale readout select the options closest to \(X_{r,c}\) and \(\bar\mu_X+\bar s_XX_{r,c}\), respectively. Numerical options appear in randomized order.

Coordinates are one-based; region-mean comparisons use two \(4\times4\) rectangles. Point and region-mean comparisons use the stored standardized field; retained pairs have gaps of at least 0.5 and 0.2, respectively. Extreme-value quadrants use the FP32 source crop's requested global maximum or minimum. Validation and test contain 2,002 and 1,007 questions per task. Training emphasizes the two point-value tasks; evaluation weights all five tasks equally.

The main-paper multiple-choice results use the QA-training checkpoint, with \(1\times1\) blocks and 31,938 updates.

\subsection{Multiple-Choice Supervision and Optimization}

For question \(i\), let \(\mathcal A_i\) be its displayed candidate letters, \(a_i^\star\) its correct letter, and \(o_{i,a}\) the vocabulary logit of letter \(a\) at the first answer position. Candidate probabilities and the choice loss are
\[
\begin{aligned}
\widehat p_i(a)&=\frac{\exp(o_{i,a})}{\sum_{a'\in\mathcal A_i}\exp(o_{i,a'})},\\
\mathcal L_{\mathrm{choice}}&=-\frac1B\sum_i\log\widehat p_i(a_i^\star).
\end{aligned}
\]
The answer-token loss uses the full vocabulary and includes the end-of-sequence token. It averages over all target tokens in the batch:
\[
\mathcal L_{\mathrm{answer}}=-\frac{1}{\sum_i L_i}
\sum_i\sum_{t=1}^{L_i}\log p_{\theta,\psi}(y_{i,t}\mid X_i,q_i,y_{i,<t}).
\]

A \emph{matched question group} shares a field, task, and ordered candidate set while changing the queried coordinates or their order, so that the correct candidate letters differ. Coordinate groups contain three questions; groups that swap the compared locations contain two. For a complete group \(G(i)\), the loss encourages a question's correct letter to score higher under that question than under the other group members:
\[
\begin{split}
\mathcal L_{\mathrm{group}}={}&\frac1B\sum_{i\in\mathcal I_G}\frac1{|G(i)|-1}\\
&\sum_{\substack{j\in G(i)\\j\ne i}}
\big[0.5-\log\widehat p_i(a_i^\star)+\log\widehat p_j(a_i^\star)\big]_+.
\end{split}
\]
Here \([u]_+=\max(u,0)\), and \(\mathcal I_G\) contains the questions belonging to complete groups in the batch. With the reconstruction loss from Eq.~\ref{eq:value-loss}, the multiple-choice objective is
\[
\begin{split}
\mathcal L_{\mathrm{MC}}={}&\mathcal L_{\mathrm{choice}}+0.02\mathcal L_{\mathrm{answer}}\\
&+0.1\mathcal L_{\mathrm{group}}+0.01\mathcal L_{\mathrm{value}}.
\end{split}
\]

QA training uses AdamW for two epochs with three questions per GPU on three GPUs and one accumulation step, giving global batch size nine and 31,938 updates. Learning rates are \(5\times10^{-5}\) for interface weights and \(5\times10^{-4}\) for gates. The schedule uses 3\% warmup and cosine decay to 20\% of the initial rate; gates start at their full rate. Matrix weight decay is \(10^{-4}\), and gradient norms are clipped at one. Computation uses BF16 mixed precision; prompt and target limits are 512 and eight tokens. Macro accuracy on a 2,000-question validation screening subset selects the checkpoint; reported scores use all 10,010 validation questions.

\newpage
\subsection{Interface Training Comparison}

In \emph{QA training}, the interface is randomly initialized, and all of its components are updated using the QA objective. In \emph{alignment and prefix initialization}, field--text alignment and prefix QA first train the spatial adapter and a prefix mapping; subsequent cross-attention QA freezes the field encoder and spatial adapter. Both configurations use the data and final-update budget specified above; the initialization configuration additionally includes the preparatory training.

Alignment uses 3.5 million distinct crops from 800 trajectories, 21 stored times, and four variables; prefix QA uses a separate file of 138,240 questions. The Qwen-14B alignment run inherits a pretrained, frozen field encoder. QA training improves validation accuracy on all five tasks (Table~\ref{tab:initialization}).

\begin{table}[ht]
\centering
\small
\begin{tabularx}{\linewidth}{@{}Yrr@{}}
\toprule
Task & QA training & Initialized \\
\midrule
Extreme-value quadrant & 98.15 & 96.00 \\
Standardized point value & 90.01 & 88.16 \\
Point comparison & 98.45 & 97.85 \\
Original-scale point value & 77.27 & 72.53 \\
Region-mean comparison & 98.80 & 98.15 \\
\midrule
Macro average & 92.54 & 90.54 \\
\bottomrule
\end{tabularx}
\caption{Validation accuracy (\%) on the same 10,010 questions. Initialized denotes alignment and prefix initialization as defined above.}
\label{tab:initialization}
\end{table}

\newpage
\subsection{Serialized-Field and Question-Only Baselines}

Table~\ref{tab:pde-test} compares the interface with alignment and prefix initialization against zero-shot Qwen prompted with the question alone or the same standardized field serialized as text. The matching interface exceeds serialized prompting by 37.28 percentage points. In 2,000 paired bootstrap resamples over 1,007 crop states, the central 95\% of the difference lies within 35.69--38.87 points. Resampling keeps all five questions for a crop together.

\FloatBarrier
\section{Single-Source Generation Experiment}

A single-source experiment uses INS-Tracer scalar fields with rectangular dimensions from 1 to 128. Its eleven query types comprise single-point, multiple-point, line-profile, and region-value readout; regional mean, standard deviation, minimum, and maximum; and regional argmin, argmax, and nearest-value localization.

At the final update 31,708, validation includes 5,626 questions across 494 field shapes. Macro answer accuracy is 72.46\% for \(1\times1\) blocks and 82.46\% for \(2\times2\) blocks; on held-out shapes it is 72.11\% and 82.91\%.

\clearpage
\twocolumn[{\begin{minipage}{\textwidth}
\section{Inference Benchmark Details}
\label{app:efficiency}
\begingroup
\centering
\small
\begin{tabular}{@{}ll rrr rrr@{}}
\toprule
& & \multicolumn{3}{c}{Fixed 32 tokens} & \multicolumn{3}{c}{Natural stopping} \\
\cmidrule(lr){3-5}\cmidrule(l){6-8}
Cells & Method & Completed & Context limit & Length limit & Completed & Context limit & Length limit \\
\midrule
1--64 & Serialized & 24/24 & 0 & 0 & 23/24 & 0 & 1 \\
1--64 & \(1\times1\) & 24/24 & 0 & 0 & 24/24 & 0 & 0 \\
1--64 & \(2\times2\) & 24/24 & 0 & 0 & 24/24 & 0 & 0 \\
65--256 & Serialized & 24/24 & 0 & 0 & 20/24 & 0 & 4 \\
65--256 & \(1\times1\) & 24/24 & 0 & 0 & 24/24 & 0 & 0 \\
65--256 & \(2\times2\) & 24/24 & 0 & 0 & 24/24 & 0 & 0 \\
257--1,024 & Serialized & 24/24 & 0 & 0 & 22/24 & 0 & 2 \\
257--1,024 & \(1\times1\) & 24/24 & 0 & 0 & 24/24 & 0 & 0 \\
257--1,024 & \(2\times2\) & 24/24 & 0 & 0 & 24/24 & 0 & 0 \\
1,025--4,096 & Serialized & 13/24 & 11 & 0 & 11/24 & 11 & 2 \\
1,025--4,096 & \(1\times1\) & 24/24 & 0 & 0 & 24/24 & 0 & 0 \\
1,025--4,096 & \(2\times2\) & 24/24 & 0 & 0 & 24/24 & 0 & 0 \\
4,097--16,384 & Serialized & 0/24 & 24 & 0 & 0/24 & 24 & 0 \\
4,097--16,384 & \(1\times1\) & 24/24 & 0 & 0 & 24/24 & 0 & 0 \\
4,097--16,384 & \(2\times2\) & 24/24 & 0 & 0 & 24/24 & 0 & 0 \\
\bottomrule
\end{tabular}
\captionof{table}{Coverage on all 120 selected test questions, with 24 questions per area group. Counts are unique questions; the three repetitions have identical completion outcomes. Fixed decoding emits 32 tokens irrespective of EOS. Natural decoding stops at EOS and has a 256-token limit. Completed denotes requests that finish the prescribed decoding procedure. Serialization is limited by the configured 32,768-token context.}
\label{tab:efficiency-coverage}
\endgroup

\medskip
\end{minipage}}]

The benchmark compares native Qwen2.5-14B-Instruct with a serialized field against the two interfaces trained for generative question answering. Both interface checkpoints are those selected by validation accuracy in Section~\ref{sec:generative-qa}. All three methods receive the same 120 test questions, selected with seed 20261028: 24 in each of the five field-area bins. Each question is timed three times. Computation uses a single NVIDIA A800-SXM4-80GB, BF16, batch size one, PyTorch 2.4.1, and scaled dot-product attention.

\paragraph{Timing and memory.}
Wall-clock measurements synchronize CUDA and run from an in-memory raw CPU array through normalization, prompt preparation, device transfer, field encoding, decoding, and detokenization. Model loading, source-file reads, and warmup are outside this interval. Field features are recomputed for each request; their projected keys and values and the text key/value cache are reused within that answer. Position caches are cleared before each request. Time to first token includes the preceding input processing and prefill.

Total peak memory is the maximum allocated GPU memory during a request. The Qwen resident baseline is measured after loading the frozen LLM and before constructing the interface; it is 27.6539106369\,GiB for all three methods. Subtracting this baseline gives the peak memory above Qwen, including interface parameters, field and text key/value caches, and activations. Reported group peaks take the maximum across the paired requests. Table~\ref{tab:efficiency-memory} retains both the absolute and baseline-subtracted measurements.

\newpage
\paragraph{Decoding and input coverage.}
Fixed-length decoding ignores end-of-sequence tokens and emits exactly 32 tokens. Natural stopping accepts an end-of-sequence token, with a maximum of 256 generated tokens. A completed natural-stopping request must reach an end-of-sequence token within that budget. Latency comparisons use requests completed by all three methods; input coverage is reported over all selected requests. The serialized baseline uses a 32,768-token context budget.

Table~\ref{tab:efficiency-coverage} reports completion across the full selection. Tables~\ref{tab:efficiency-details} and~\ref{tab:efficiency-memory} summarize latency and memory by field-area bin, including input lengths, latency quantiles, and natural-stopping results. Table~\ref{tab:efficiency-large} reports interface cost for the largest fields.

\par\medskip\noindent\begin{minipage}{\linewidth}
\centering
\small
\setlength{\tabcolsep}{3pt}
\begin{tabular}{@{}llrrr@{}}
\toprule
Decoding & Block shape & TTFT (ms) & Latency (s) & Peak (GiB) \\
\midrule
Fixed & \(1\times1\) & 54.7 & 1.210 & 0.350 \\
Fixed & \(2\times2\) & 53.1 & 1.191 & 0.205 \\
Natural & \(1\times1\) & 53.9 & 1.257 & 0.350 \\
Natural & \(2\times2\) & 52.6 & 1.251 & 0.205 \\
\bottomrule
\end{tabular}
\captionof{table}{Interface cost on all 24 questions with 4,097--16,384 cells, with three repetitions each. Both interfaces complete all questions. Serialization exceeds the configured context for every question in this group. Latency and TTFT are means. Memory is the maximum allocated peak minus the 27.654 GiB Qwen resident baseline. The corresponding total peaks are 28.004 GiB for \(1\times1\) and 27.858 GiB for \(2\times2\) under both decoding rules.}
\label{tab:efficiency-large}
\end{minipage}\par

\clearpage
\twocolumn[{\begin{minipage}{\textwidth}
\begingroup
\centering
\small
\setlength{\tabcolsep}{3pt}
\begin{tabular}{@{}lll r rrr rrrr@{}}
\toprule
Decoding & Cells & Method & \(N\) & Text tokens & \(M\) & Output tokens & TTFT (ms) & Mean (s) & P50 (s) & P95 (s) \\
\midrule
Fixed & 1--64 & Serialized & 24 & 577.3 & 0.0 & 32.0 & 99.2 & 1.209 & 1.210 & 1.288 \\
Fixed & 1--64 & \(1\times1\) & 24 & 187.7 & 31.8 & 32.0 & 53.5 & 1.183 & 1.181 & 1.273 \\
Fixed & 1--64 & \(2\times2\) & 24 & 187.7 & 12.8 & 32.0 & 52.3 & 1.202 & 1.195 & 1.337 \\
Fixed & 65--256 & Serialized & 24 & 2254.4 & 0.0 & 32.0 & 334.1 & 1.455 & 1.445 & 1.661 \\
Fixed & 65--256 & \(1\times1\) & 24 & 223.7 & 152.5 & 32.0 & 56.7 & 1.188 & 1.184 & 1.293 \\
Fixed & 65--256 & \(2\times2\) & 24 & 223.7 & 47.1 & 32.0 & 56.1 & 1.198 & 1.200 & 1.234 \\
Fixed & 257--1,024 & Serialized & 24 & 8858.8 & 0.0 & 32.0 & 1414.2 & 3.016 & 3.239 & 4.133 \\
Fixed & 257--1,024 & \(1\times1\) & 24 & 181.4 & 658.5 & 32.0 & 50.7 & 1.194 & 1.194 & 1.252 \\
Fixed & 257--1,024 & \(2\times2\) & 24 & 181.4 & 173.5 & 32.0 & 51.0 & 1.178 & 1.185 & 1.235 \\
Fixed & 1,025--4,096 & Serialized & 13 & 24451.0 & 0.0 & 32.0 & 4739.6 & 7.704 & 7.980 & 9.957 \\
Fixed & 1,025--4,096 & \(1\times1\) & 13 & 195.9 & 1831.7 & 32.0 & 52.4 & 1.186 & 1.193 & 1.314 \\
Fixed & 1,025--4,096 & \(2\times2\) & 13 & 195.9 & 473.7 & 32.0 & 52.6 & 1.187 & 1.192 & 1.254 \\
Natural & 1--64 & Serialized & 23 & 554.1 & 0.0 & 17.9 & 96.2 & 0.706 & 0.374 & 1.587 \\
Natural & 1--64 & \(1\times1\) & 23 & 179.0 & 30.8 & 7.3 & 49.1 & 0.279 & 0.237 & 0.598 \\
Natural & 1--64 & \(2\times2\) & 23 & 179.0 & 12.5 & 7.3 & 49.7 & 0.281 & 0.237 & 0.594 \\
Natural & 65--256 & Serialized & 20 & 2277.1 & 0.0 & 26.1 & 338.6 & 1.258 & 0.840 & 3.879 \\
Natural & 65--256 & \(1\times1\) & 20 & 185.9 & 157.3 & 24.9 & 51.1 & 0.942 & 0.271 & 5.930 \\
Natural & 65--256 & \(2\times2\) & 20 & 185.9 & 48.8 & 24.9 & 51.9 & 0.927 & 0.277 & 5.917 \\
Natural & 257--1,024 & Serialized & 22 & 8853.5 & 0.0 & 39.5 & 1412.1 & 3.521 & 2.347 & 11.033 \\
Natural & 257--1,024 & \(1\times1\) & 22 & 179.3 & 658.7 & 16.6 & 50.2 & 0.633 & 0.237 & 2.845 \\
Natural & 257--1,024 & \(2\times2\) & 22 & 179.3 & 173.3 & 16.6 & 50.5 & 0.613 & 0.235 & 2.595 \\
Natural & 1,025--4,096 & Serialized & 11 & 24666.2 & 0.0 & 67.1 & 4799.9 & 11.572 & 6.837 & 28.845 \\
Natural & 1,025--4,096 & \(1\times1\) & 11 & 183.3 & 1843.1 & 24.6 & 49.4 & 0.924 & 0.246 & 3.186 \\
Natural & 1,025--4,096 & \(2\times2\) & 11 & 183.3 & 476.8 & 24.5 & 50.1 & 0.901 & 0.239 & 3.046 \\
\bottomrule
\end{tabular}
\captionof{table}{Paired timing details on the common completion set for each area and decoding rule. \(N\) counts unique questions; each has three repetitions. TTFT is mean time to the first token from the raw in-memory field. Text and output token counts and field-feature positions \(M\) are means. The final three columns give the mean, median, and 95th percentile of total latency across timed repetitions.}
\label{tab:efficiency-details}
\endgroup

\par\bigskip
\begingroup
\centering
\small
\setlength{\tabcolsep}{4pt}
\begin{tabular}{@{}llr rrr rrr@{}}
\toprule
& & & \multicolumn{3}{c}{Total allocated peak (GiB)} & \multicolumn{3}{c}{Peak above Qwen (GiB)} \\
\cmidrule(lr){4-6}\cmidrule(l){7-9}
Decoding & Cells & Paired \(N\) & Serialized & \(1\times1\) & \(2\times2\) & Serialized & \(1\times1\) & \(2\times2\) \\
\midrule
Fixed & 1--64 & 24 & 27.997 & 27.870 & 27.870 & 0.344 & 0.217 & 0.216 \\
Fixed & 65--256 & 24 & 28.693 & 27.939 & 27.938 & 1.039 & 0.285 & 0.284 \\
Fixed & 257--1,024 & 24 & 31.723 & 27.839 & 27.835 & 4.070 & 0.185 & 0.182 \\
Fixed & 1,025--4,096 & 13 & 36.912 & 27.879 & 27.865 & 9.258 & 0.225 & 0.212 \\
Natural & 1--64 & 23 & 27.976 & 27.816 & 27.815 & 0.322 & 0.162 & 0.162 \\
Natural & 65--256 & 20 & 28.693 & 27.840 & 27.839 & 1.039 & 0.186 & 0.185 \\
Natural & 257--1,024 & 22 & 31.723 & 27.839 & 27.835 & 4.070 & 0.185 & 0.182 \\
Natural & 1,025--4,096 & 11 & 36.912 & 27.843 & 27.827 & 9.258 & 0.189 & 0.173 \\
\bottomrule
\end{tabular}
\captionof{table}{Memory on the common completion set for each area and decoding rule, with three repetitions per question. Each entry is the maximum across the paired requests. The measured Qwen resident baseline is 27.6539106369 GiB for all three methods. Subtracting it retains interface parameters, field and text key/value caches, and activations in the reported peak.}
\label{tab:efficiency-memory}
\endgroup

\end{minipage}}]

\clearpage
\twocolumn[{\begin{minipage}{\textwidth}
\centering
\small
\setlength{\tabcolsep}{4pt}
\begin{tabularx}{\linewidth}{@{}Yrrrrrr@{}}
\toprule
Task & Questions & In-context & Context limit & Correct & All (\%) & In-context (\%) \\
\midrule
Single point & 1,929 & 902 & 1,027 & 442 & 22.91 & 49.00 \\
Multiple points & 1,564 & 534 & 1,030 & 78 & 4.99 & 14.61 \\
Line profile & 1,697 & 668 & 1,029 & 133 & 7.84 & 19.91 \\
Region values & 1,463 & 432 & 1,031 & 108 & 7.38 & 25.00 \\
Region mean & 1,483 & 693 & 790 & 304 & 20.50 & 43.87 \\
Region standard deviation & 1,499 & 677 & 822 & 343 & 22.88 & 50.66 \\
Region minimum & 1,453 & 681 & 772 & 355 & 24.43 & 52.13 \\
Region maximum & 1,497 & 686 & 811 & 382 & 25.52 & 55.69 \\
Region argmin & 1,886 & 875 & 1,011 & 185 & 9.81 & 21.14 \\
Region argmax & 1,903 & 886 & 1,017 & 197 & 10.35 & 22.23 \\
Nearest-value location & 1,903 & 885 & 1,018 & 135 & 7.09 & 15.25 \\
Point difference & 1,042 & 488 & 554 & 122 & 11.71 & 25.00 \\
Region-mean difference & 1,020 & 478 & 542 & 183 & 17.94 & 38.28 \\
Threshold fraction & 1,030 & 483 & 547 & 88 & 8.54 & 18.22 \\
\midrule
Macro average / total counts & 21,369 & 9,368 & 12,001 & 3,055 & 14.42 & 32.21 \\
\bottomrule
\end{tabularx}
\captionof{table}{Native Qwen generative results. All includes every test question; In-context includes every question whose prompt fits the input budget. Incorrect and malformed responses remain in both denominators. Overall accuracy is the macro average across tasks.}
\label{tab:native-generation-tasks}

\medskip
\end{minipage}}]

\section{Native Qwen Generative Baseline}
\label{app:native-generation}

The baseline supplies the field as numerical text to frozen Qwen2.5-14B-Instruct, without an interface. Evaluation uses full-vocabulary greedy decoding, no prompt truncation, and a maximum of 256 generated tokens. The context limit is 32,768 tokens, leaving an input budget of 32,512. The 21,369-question test evaluation excludes the same question IDs for all methods when native Qwen reaches the generation limit.

For this evaluation, let \(N_t\) be the total questions of task \(t\), \(I_t\) the questions whose prompts fit the input budget, and \(C_t\) the correct answers. All-question task accuracy is \(C_t/N_t\); in-context task accuracy is \(C_t/I_t\). Overall accuracy is the macro average of the fourteen task accuracies. Incorrect and malformed responses count as errors in both measures. Only context-overflow cases are excluded from \(I_t\).

Table~\ref{tab:native-generation-tasks} reports counts and accuracies for each task.

\end{document}